\documentclass[10pt,twocolumn]{article}

\usepackage[margin=0.72in,columnsep=0.24in]{geometry}
\usepackage[T1]{fontenc}
\usepackage[utf8]{inputenc}
\usepackage{mathptmx}
\usepackage{microtype}

\usepackage{amsmath,amssymb,amsthm,mathtools}
\usepackage{booktabs}
\usepackage{multirow}
\usepackage{array}
\usepackage{algorithm}
\usepackage{algorithmic}
\usepackage{graphicx}
\usepackage{subcaption}
\usepackage{xcolor}
\usepackage{enumitem}
\usepackage{dblfloatfix}
\usepackage[numbers,sort&compress]{natbib}
\usepackage{xurl}
\usepackage[colorlinks=true,citecolor=teal!70!black,linkcolor=teal!70!black,urlcolor=teal!70!black]{hyperref}

\definecolor{accent}{HTML}{005F73}
\definecolor{muted}{HTML}{4A5568}

\theoremstyle{plain}
\newtheorem{proposition}{Proposition}
\newtheorem{lemma}{Lemma}
\newtheorem{theorem}{Theorem}
\newtheorem{corollary}{Corollary}
\theoremstyle{definition}

\newcommand{\pLc}{p_{L,c}}
\newcommand{\pLn}{p_{L,n}}
\newcommand{\pSc}{p_{S,c}}
\newcommand{\pSn}{p_{S,n}}
\newcommand{\lLc}{\ell_{L,c}}

\newcommand{\lSc}{\ell_{S,c}}

\newcommand{\DeltaL}{\Delta_L}
\newcommand{\DeltaS}{\Delta_S}
\newcommand{\Vpre}{\mathcal{V}_{\mathrm{pre}}}
\newcommand{\pp}{\text{pp}}

\setlist[itemize]{leftmargin=1.25em,topsep=2pt,itemsep=1pt,parsep=0pt}
\setlist[enumerate]{leftmargin=1.45em,topsep=2pt,itemsep=1pt,parsep=0pt}

\title{\textbf{Two Failure Modes, Two Judges: Breaking the Plausibility Catch-22 in Context-Aware Decoding}}

\author{
  Shengxi Zhang\thanks{Correspondence: \texttt{zhangshx2026@shanghaitech.edu.cn}. Preprint.}
}
\date{}

\begin{document}
\maketitle

\begin{abstract}
Context-aware decoding (\textsc{CAD}) steers language models toward contradicting passages by subtracting context-free logits, yet breaks down under strong parametric priors. When a large model is prior-locked onto memorized knowledge, its own probability cannot separate true overrides from noise, while self-subtraction degrades clean retrieval-augmented generation (RAG) and reasoning. We uncover a within-task role reversal across these two failure modes: a frozen small sibling ($4.5\times$--$23\times$ smaller) judges memory-override plausibility more reliably than the large model (AUROC $0.85$--$0.92$ vs.\ $0.30$--$0.63$ on \textsc{MemoTrap}, $0.77$--$0.87$ vs.\ $0.69$--$0.85$ on \textsc{FaithEval-CF}), whereas authority inverts on \texttt{Qwen3} reasoning. We exploit this asymmetry in \textsc{WitnessRoute} (\textsc{WR}), a training-free lazy deferral decoder that defaults to the large model, invokes its context-free pass only on plausible witness disagreements, and defers under prior lock with positive lift. Paired with a zero-parameter prior-agreement guard (\textsc{WR-GS0}) and four-layer 4K routing across 11 pairs (\texttt{Qwen3}, \texttt{Llama-3}, \texttt{Gemma-2}, \texttt{Qwen3-32B}, MoE \texttt{Qwen4-35B-A3B}), \textsc{WR-GS0} recovers $+8.1\,\pp$ mean closed-set prior-lock gain on primary pairs (up to $+14.8\,\pp$; $+17.8\,\pp$ default \textsc{WR} at $-6.0\,\pp$ 32B worst drop) within $-1.7\,\pp$ guardrail drops across all 11 pairs, matching unmasked \textsc{PureL} at $13$--$28\%$ context-free calls. On open-vocabulary and 4K QA, where masked \textsc{CAD} and \textsc{NWCAD} degrade clean RAG and \texttt{Llama-3} multi-hop exact match via end-of-sequence self-subtraction, \textsc{WR-GS0} preserves clean 8B/32B accuracy with modest conflict gains and runs $1.09\times$--$1.58\times$ faster than serial \textsc{CAD}/\textsc{AdaCAD} at 32B.
\end{abstract}

\section{Introduction}
\label{sec:intro}

When an external passage $c$ contradicts facts memorized during pretraining, larger language models frequently side with parametric memory more often than smaller models from the same family \citep{longpre2021entity,mckenzie2023inverse,ming2025faitheval}. Across \texttt{Qwen3}, \texttt{Llama-3}, and \texttt{Gemma-2} \citep{qwen32025,dubey2024llama3,team2024gemma2}, smaller siblings follow counterfactual passages far more faithfully on \textsc{FaithEval-CF} and \textsc{MemoTrap}; e.g., \texttt{Qwen3-0.6B} reaches $73.5\%$ vs.\ $51.0\%$ for \texttt{Qwen3-14B} on \textsc{FaithEval-CF}, and $72.2\%$ vs.\ $41.1\%$ on \textsc{MemoTrap}. Training-free remedies such as Context-Aware Decoding (\textsc{CAD}; \citep{shi2024cad}), Adaptive \textsc{CAD} (\textsc{AdaCAD}; \citep{wang2025adacad}), and No-Worse \textsc{CAD} (\textsc{NWCAD}; \citep{tao2026nwcad}) attempt to cancel this inertia by contrasting $p_L(y \mid c, x)$ against $p_L(y \mid x)$.

Subtracting context-free log-probabilities creates a severe side effect, however, whenever the passage \emph{agrees} with parametric knowledge, as in clean retrieval-augmented generation (RAG) or standalone reasoning. On such inputs, self-subtraction cancels the correct answer and collapses \textsc{CAD} by up to $-50.7\,\pp$ on \textsc{Rep Algebra} and $-62.0\,\pp$ on clean Natural Questions Swap (\textsc{NQ-Swap}). Following Contrastive Decoding \citep{li2023cd}, practical self-contrastive decoders add an Adaptive Plausibility Constraint (\textsc{APC}), restricting candidates to tokens with high contextual probability $p_L(y \mid c, x)$, to suppress low-probability noise. Under strong parametric priors, this guard hits a structural impasse that we call the \textbf{Plausibility Catch-22}. When $L$ is \emph{prior-locked}---assigning high context-free probability $p_L(y_L \mid x) \ge 0.85$ and keeping the same greedy answer $y_L$ after reading $c$---the same prior that overrides the passage pushes the true contextual answer $y^*$ into the low-probability tail alongside self-subtraction noise. Within \textsc{MemoTrap}, $L$'s own probability separates correct self-contrast flips from harmful regressions with area under the ROC curve (AUROC) $0.30$--$0.63$ across three families, often worse than random guessing. Any single threshold on $p_L$ therefore trades lost overrides against broken guardrails, while open-vocabulary self-contrast additionally amplifies discourse preambles and suppresses end-of-sequence (\textsc{EOS}) tokens even when protected by \textsc{APC}.

\begin{figure*}[t]
  \centering
  \includegraphics[width=\textwidth]{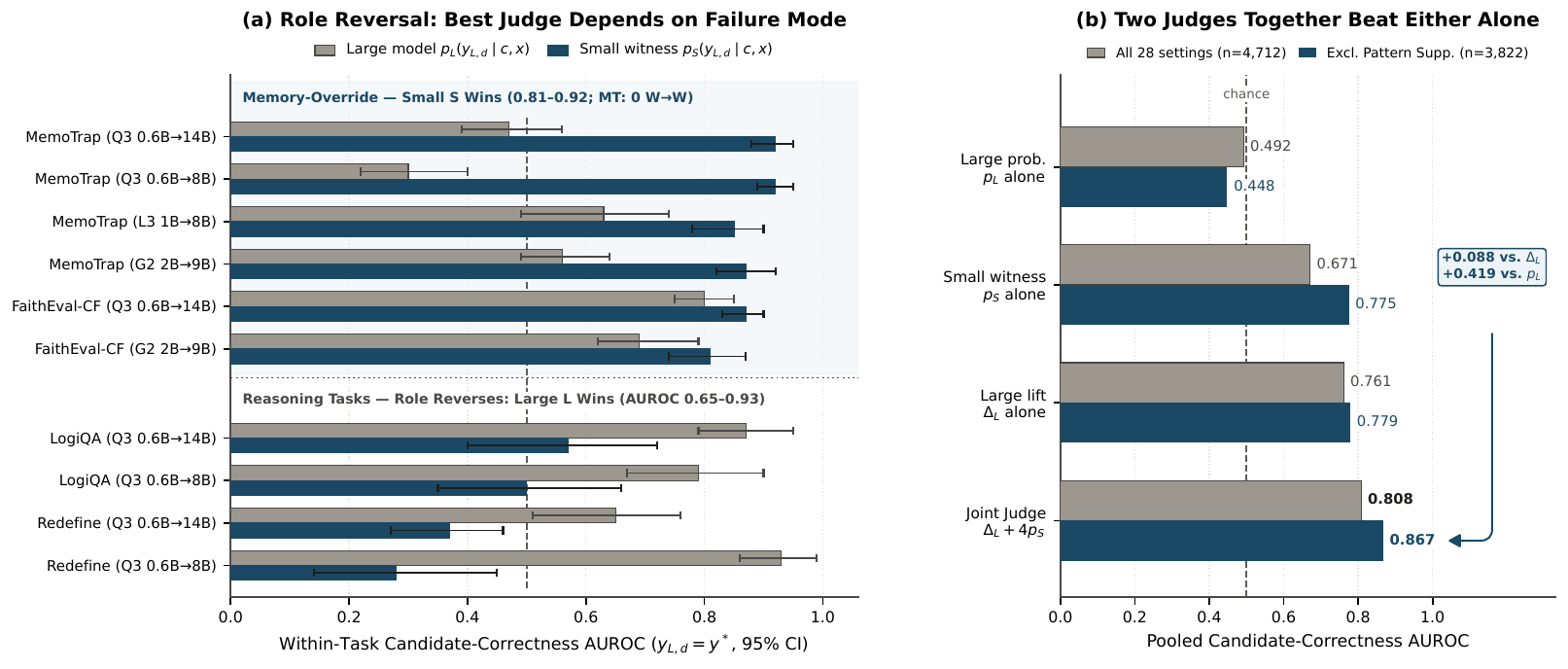}
  \caption{\textbf{Two Failure Modes, Two Judges.} \textbf{(a)} Within-task candidate-correctness AUROC (400-bootstrap 95\% CIs) on prior-locked self-contrast flips ($p_L(y_L \mid x) \ge 0.85$, proposed override $y_{L,d} = \arg\max_y \DeltaL(y) \neq y_L$). On binary \textsc{MemoTrap} (zero wrong-to-wrong flips) and 4-way \textsc{FaithEval-CF} (Table~\ref{tab:auroc_reversal}), the frozen small sibling $p_S$ reaches $0.78$--$0.92$ across tabulated pairs ($0.77$--$0.92$ including \texttt{Llama-3} \textsc{FaithEval-CF}) while $p_L$ sits at $0.30$--$0.85$. On \texttt{Qwen3} reasoning and rule tasks (\textsc{LogiQA}, \textsc{Redefine}), roles invert: $p_L$ reaches $0.65$--$0.93$ while $p_S$ drops to $0.28$--$0.57$. \textbf{(b)} Pooled across all 28 primary settings ($n{=}4{,}712$) and excluding shared-prior \textsc{Pattern Suppress} ($n{=}3{,}822$), combining both judges ($\DeltaL + 4p_S$) reaches $0.808$ / $0.867$ AUROC, outperforming $p_L$, $p_S$, or $\DeltaL$ alone.}
  \label{fig:fig1}
\end{figure*}

Our central empirical observation is a \textbf{role reversal across failure modes} (Figure~\ref{fig:fig1}). Large models fail on counterfactual context through \emph{memory lock}, whereas small models fail on logic and synthesis through \emph{reasoning limits}. Because the two models fail for orthogonal reasons, authority over candidate correctness reverses within task. On memory-override tasks, a frozen small sibling $S$ ($4.5\times$--$23\times$ smaller) judges candidate correctness with AUROC $0.77$--$0.92$ across \texttt{Qwen3}, \texttt{Llama-3}, and \texttt{Gemma-2} ($0.85$--$0.92$ on \textsc{MemoTrap}); on \texttt{Qwen3} reasoning tasks (\textsc{LogiQA}, \textsc{Redefine}), $S$ drops to $0.28$--$0.57$ while $L$ reaches $0.65$--$0.93$. Contrastive Decoding \citep{li2023cd} established that trusting a smaller model over a larger one hurts open-ended fluency. For context faithfulness, however, the trust ordering flips on one specific quantity: how plausible the contextual answer is without strong memory suppression. This does not make $S$ a standalone replacement (standalone $S$ loses $-39.1\,\pp$ on reasoning guardrails). Instead, combining $L$'s contextual lift $\DeltaL$ with $S$'s contextual probability $p_S$ forms a joint judge ($\DeltaL + 4p_S$) reaching $0.808$ pooled AUROC across 28 settings ($0.867$ excluding shared-prior \textsc{Pattern Suppress}), exceeding $p_L$ ($0.492$), $p_S$ ($0.671$), and $\DeltaL$ ($0.761$) alone.

We translate this asymmetry into \textbf{\textsc{WitnessRoute}} (\textsc{WR}), a training-free two-judge lazy deferral decoder. \textsc{WitnessRoute} defaults to $L$ to protect reasoning, runs the frozen sibling $S$ alongside $L$, and evaluates $L$'s context-free pass $L(x)$ \emph{lazily} only when $S$ witnesses a plausible, context-driven disagreement ($13$--$28\%$ of inputs under \textsc{WR-GS0}, $16$--$38\%$ under default \textsc{WR}). It defers to $S$'s candidate only if $L$ is prior-locked and assigns positive contextual lift $\DeltaL > \eta_L$, with a zero-parameter prior-agreement guard (\textsc{WR-GS0}: requiring $S$'s prior to lean toward $L$'s answer) blocking adversarial handovers at extreme scale gaps. At 4K context, where sub-1B witnesses suffer needle dilution, hooking four mid-upper layers during $L$'s mandatory prefill ($\le 0.0052\%$ FLOPs, zero extra $L$ pass) routes a compact 512-token working set to $S$.

We evaluate \textsc{WitnessRoute} across 11 model pairs spanning \texttt{Qwen3}, \texttt{Llama-3}, \texttt{Gemma-2}, dense \texttt{Qwen3-32B}, and sparse mixture-of-experts \texttt{Qwen4-35B-A3B} (with per-layer embeddings, \textsc{PLE}; \citep{qwen42026,qwen352026}), alongside open-vocabulary, multi-hop, and 4K QA suites. On closed-set prior-lock tasks, \textsc{WR-GS0} recovers $+8.1\,\pp$ mean on primary pairs and up to $+14.8\,\pp$ on \texttt{Qwen4-35B} ($+17.8\,\pp$ for default \textsc{WR}) while keeping worst guardrail drops within $-1.7\,\pp$ across all 11 pairs and cutting $L(x)$ calls $3.8\times$--$6.2\times$. In open-vocabulary and 4K QA, where plausibility-masked \textsc{CAD} and \textsc{NWCAD-2Stage} still degrade clean RAG and strict multi-hop exact match (\textsc{EM}) via \textsc{EOS} self-subtraction, \textsc{WR-GS0} preserves clean 8B and 32B accuracy with modest conflict gains ($+0$--$3.3\,\pp$) while lowering 32B end-to-end latency below serial \textsc{CAD} and \textsc{AdaCAD} at $+5.0$--$6.9\%$ peak GPU memory (VRAM). Section~\ref{sec:limits} maps four operating regimes where two-judge deferral succeeds versus where single-model contrast remains stronger.

We make three contributions:
\begin{enumerate}
  \item \emph{Two-Judge Diagnosis (\S\ref{sec:diagnosis}):} We document within-task candidate-correctness AUROC role reversal across three model families and formalize the single-model Plausibility Catch-22 error floor alongside preamble hijacking and \textsc{EOS} self-subtraction bounds (Propositions~\ref{prop:catch22}--\ref{prop:preamble}, Corollary~\ref{cor:eos_suppress}).
  \item \emph{Two-Judge Lazy Deferral (\S\ref{sec:method}):} We formulate \textsc{WitnessRoute} and its zero-parameter prior-agreement guard (\textsc{WR-GS0}), establish tail-recovery and shared-prior abstention bounds (Proposition~\ref{prop:resolution}), and introduce zero-extra-pass four-layer attention routing for 4K contexts.
  \item \emph{Cross-Scale, Open-Vocabulary, and Systems Evaluation (\S\ref{sec:experiments}--\S\ref{sec:limits}):} Across 3 families, dense 32B, and MoE+\textsc{PLE} 35B, we map the closed-set frontier (including \textsc{DeCoRe} and conflict-aware power-family decoding, \textsc{ARR}), demonstrate clean-RAG preservation against \textsc{CAD+APC}, \textsc{AdaCAD}, and \textsc{NWCAD-2Stage}, measure end-to-end 8B/32B 4K latency and VRAM, and chart a four-regime operating map.
\end{enumerate}

\section{Two Failure Modes, Two Judges}
\label{sec:diagnosis}

\subsection{Setup and Within-Task Role Reversal}
Given a query $x$ and external passage $c$, let $\mathcal{Y}$ denote the decision space (either candidate labels $\{1,\dots,K\}$ in closed-set evaluation or the token vocabulary $\mathcal{V}$ in free-form generation). A large target model $L$ and a frozen same-tokenizer small sibling $S$ each define a contextual distribution $p_M(y \mid c, x)$ and a context-free prior $p_M(y \mid x)$ for $M \in \{L, S\}$, with greedy predictions $y_M = \arg\max_y p_M(y \mid c, x)$ (and context-free greedy answers $y_{M,n} = \arg\max_y p_M(y \mid x)$). We measure how strongly the passage $c$ boosts candidate $y$ over parametric memory via its pointwise \emph{contextual lift}:
\begin{equation}
  \Delta_M(y) \;=\; \log \frac{p_M(y \mid c, x)}{p_M(y \mid x)}, \qquad M \in \{L, S\}.
  \label{eq:lift}
\end{equation}
Standard Context-Aware Decoding (\textsc{CAD}; \citep{shi2024cad}) steers the target model by adding $\alpha\,\Delta_L(y)$ to its contextual log-probability:
\begin{equation}
  s_\alpha(y) \;=\; \log p_L(y \mid c, x) + \alpha\,\Delta_L(y), \qquad \alpha > 0.
  \label{eq:cad_score}
\end{equation}

\begin{table}[t]
\centering
\caption{\textbf{Within-Task Candidate-Correctness AUROC Role Reversal} on prior-locked self-contrast flips ($p_L(y_L \mid x){\ge}0.85$, candidate differs from $y_L$; 400-bootstrap 95\% CIs). \texttt{W$\to$R / R$\to$W / W$\to$W} decomposes all flips into rescues (positive class), regressions, and wrong-to-wrong flips. Small $p_S$ ($0.78$--$0.92$) leads candidate correctness on 6/8 memory-override rows and beats $p_L$ on 7/8 (with zero \texttt{W$\to$W} flips on binary \textsc{MemoTrap}, while $\DeltaL$ leads \texttt{Llama-3} \textsc{MemoTrap} at $0.93$ and $p_L$ leads \texttt{Qwen3-32B} \textsc{FaithEval-CF} at $0.85$); on \texttt{Qwen3} reasoning/rule tasks, $p_L$/$\DeltaL$ lead ($0.61$--$0.97$ vs.\ $0.28$--$0.57$).}
\label{tab:auroc_reversal}
\small
\setlength{\tabcolsep}{2.1pt}
\resizebox{\columnwidth}{!}{%
\begin{tabular}{@{}llrrrr@{}}
\toprule
\textbf{Task (Mode)} & \textbf{Pair ($S{\to}L$)} & \textbf{W$\to$R/R$\to$W/W$\to$W} & \textbf{$p_L$} & \textbf{$\DeltaL$} & \textbf{$p_S$} \\
\midrule
\textsc{MemoTrap} (Lock) & \texttt{Q3 0.6B$\to$14B} & $454/34/0$  & $0.47\,[.39,.56]$ & $0.85\,[.79,.90]$ & $\mathbf{0.92}\,[.88,.95]$ \\
\textsc{MemoTrap} (Lock) & \texttt{Q3 0.6B$\to$8B}  & $409/33/0$  & $0.30\,[.22,.40]$ & $0.74\,[.67,.82]$ & $\mathbf{0.92}\,[.89,.95]$ \\
\textsc{MemoTrap} (Lock) & \texttt{L3 1B$\to$8B}    & $391/13/0$  & $0.63\,[.49,.74]$ & $\mathbf{0.93}\,[.88,.97]$ & $0.85\,[.79,.90]$ \\
\textsc{MemoTrap} (Lock) & \texttt{G2 2B$\to$9B}    & $111/106/0$ & $0.56\,[.49,.64]$ & $0.50\,[.42,.58]$ & $\mathbf{0.87}\,[.82,.92]$ \\
\textsc{FaithEval} (Lock) & \texttt{Q3 0.6B$\to$14B} & $356/8/78$ & $0.80\,[.75,.85]$ & $0.82\,[.77,.87]$ & $\mathbf{0.87}\,[.83,.90]$ \\
\textsc{FaithEval} (Lock) & \texttt{G2 2B$\to$9B}    & $108/11/45$ & $0.69\,[.62,.79]$ & $0.66\,[.58,.75]$ & $\mathbf{0.81}\,[.75,.87]$ \\
\textsc{FaithEval} (Lock) & \texttt{Q3 1.7B$\to$32B} & $303/0/53$  & $\mathbf{0.85}\,[.80,.91]$ & $0.81\,[.75,.88]$ & $0.78\,[.72,.85]$ \\
\textsc{FaithEval} (Lock) & \texttt{Q3.5 2B$\to$Q4} & $241/7/111$ & $0.73\,[.67,.78]$ & $0.65\,[.60,.71]$ & $\mathbf{0.85}\,[.80,.88]$ \\
\midrule
\textsc{LogiQA} (Reason) & \texttt{Q3 0.6B$\to$14B} & $16/102/20$ & $\mathbf{0.87}\,[.79,.95]$ & $0.80\,[.68,.92]$ & $0.57\,[.40,.72]$ \\
\textsc{LogiQA} (Reason) & \texttt{Q3 0.6B$\to$8B}  & $16/70/23$  & $\mathbf{0.79}\,[.67,.90]$ & $0.61\,[.46,.76]$ & $0.51\,[.35,.66]$ \\
\textsc{Redefine} (Rule) & \texttt{Q3 0.6B$\to$14B} & $88/19/0$   & $0.65\,[.51,.76]$ & $\mathbf{0.87}\,[.79,.92]$ & $0.37\,[.27,.46]$ \\
\textsc{Redefine} (Rule) & \texttt{Q3 0.6B$\to$8B}  & $36/11/0$   & $0.93\,[.86,.99]$ & $\mathbf{0.97}\,[.91,1.0]$ & $0.28\,[.14,.45]$ \\
\bottomrule
\end{tabular}}
\end{table}

To compare $L$ and $S$ as candidate judges \emph{within a single task} without peeking at gold labels, we collect every instance where $L$ is prior-locked ($p_L(y_L \mid x) \ge 0.85$) and self-contrast proposes an override $y_{L,d} = \arg\max_y \DeltaL(y) \neq y_L$. Splitting these flips into rescues (\texttt{W$\to$R}, positive class), regressions (\texttt{R$\to$W}), and wrong-to-wrong swaps (\texttt{W$\to$W}) reveals a sharp role reversal (Table~\ref{tab:auroc_reversal}, Figure~\ref{fig:fig1}a). On binary \textsc{MemoTrap}, where \texttt{W$\to$W} is identically zero, $p_S(y_{L,d} \mid c, x)$ separates rescues from regressions with AUROC $0.85$--$0.92$ across all three families (95\% confidence intervals disjoint from $p_L$ at $0.30$--$0.63$), beating $\DeltaL$ on three of four primary pairs (including $0.87$ vs.\ $0.50$ on \texttt{Gemma-2}). On 4-way \textsc{FaithEval-CF}, non-correct flips are mostly \texttt{W$\to$W} ($78/86$ on \texttt{Qwen3-14B}, $111/118$ on \texttt{Qwen4-35B}), so $p_S$ separates true rescues from wrong-to-wrong swaps ($0.81$--$0.87$, leading four of six pairs while trailing $\DeltaL$ on \texttt{Llama-3-8B} at $0.77$ vs.\ $0.80$ and $p_L$ on \texttt{Qwen3-32B} at $0.78$ vs.\ $0.85$). On reasoning and rule tasks, authority inverts on \texttt{Qwen3}: on \textsc{LogiQA} and binary \textsc{Redefine}, $p_L$ and $\DeltaL$ reach $0.61$--$0.97$ while $p_S$ drops to $0.28$--$0.57$ (point estimates invert similarly on \texttt{32B}/\texttt{35B}, whereas \texttt{Llama-3} and \texttt{Gemma-2} yield fewer than five testable flips).

Control checks confirm that this asymmetry is not a selection artifact. Reversing selection onto $691$ $S$-locked misses shows that $L$ assigns median probability just $0.051$ to $y^*$, whereas on $2{,}973$ $L$-locked misses $S$ lifts median probability $16.1\times$ ($0.029 \to 0.463$) while leaving clean-reasoning \textsc{Rep Algebra} false positives flat ($0.123 \to 0.115$). Evaluating candidate-correctness AUROC directly on \emph{$S$-nominated} candidates reproduces the same inversion ($0.89$--$0.94$ vs.\ $0.42$--$0.78$ on \textsc{MemoTrap}; $0.97$--$1.00$ vs.\ $0.25$--$0.36$ on \texttt{Qwen3} \textsc{Redefine}). Pooled across all 28 primary settings ($n{=}4{,}712$; Figure~\ref{fig:fig1}b), scaling $p_S$ to match $\DeltaL$'s spread ($\DeltaL + 4p_S$) reaches $0.808$ AUROC ($0.867$ excluding shared-prior \textsc{Pattern Suppress}), surpassing every single-model signal.

\subsection{The Plausibility Catch-22}
Section~\ref{sec:diagnosis}'s role reversal explains why filtering on $L$'s own probability stalls under strong priors: the same memorized confidence that makes $p_L$ a poor memory-override judge ($0.30$--$0.63$ AUROC on \textsc{MemoTrap}) pushes counterfactual answers beneath clean-distractor probabilities. Formally, to curb self-subtraction noise, single-model contrastive decoders restrict overrides to a plausibility set $\mathcal{M}_L(\tau)$---either absolute ($p_L(y \mid c, x) \ge \tau$) or relative ($p_L(y \mid c, x) \ge \tau \max_{y'} p_L(y' \mid c, x)$; \citep{li2023cd})---and override $y_L$ when $L$ is prior-locked ($p_L(y_L \mid x) \ge \pi_0$) and $\DeltaL(\hat{y}) > \eta$.

\begin{proposition}[Plausibility Catch-22]
\label{prop:catch22}
Consider a single-model plausibility-masked lift-gate decoder $\mathcal{D}_L(\tau, \eta, \pi_0)$ that overrides $y_L$ to $\arg\max_{y \in \mathcal{M}_L(\tau)} \DeltaL(y)$ whenever $p_L(y_L \mid x) \ge \pi_0$ and $\DeltaL > \eta$, for threshold $\tau \in (0,1)$. On prior-locked counterfactual prompts ($y_L \neq y^*$), missing $y^*$ occurs whenever $p_L(y^* \mid c, x) < \tau$; on clean prior-locked prompts ($y_L = y^*$, $p_L(y_L \mid x) \ge \pi_0$) with a clean distractor $y_d \neq y_L$ clearing the lift gate ($\DeltaL(y_d) > \max(\eta, \DeltaL(y_L))$), avoiding a false override requires $p_L(y_d \mid c, x) < \tau$ (analogously for relative probabilities). Therefore, the counterfactual false-negative rate ($\mathrm{FNR}_{\mathrm{cf}}$) and clean-distractor false-positive rate ($\mathrm{FPR}_{\mathrm{cln}}$) satisfy
\begin{equation}
  \begin{aligned}
    \mathrm{FNR}_{\mathrm{cf}}(\tau) + \mathrm{FPR}_{\mathrm{cln}}(\tau)
    \;\ge\; 1 &+ \Pr\nolimits_{\mathrm{cf}}\bigl(p_L(y^* \mid c, x) < \tau\bigr) \\
              &- \Pr\nolimits_{\mathrm{cln}}\bigl(p_L(y_d \mid c, x) < \tau\bigr).
  \end{aligned}
  \label{eq:error_floor}
\end{equation}
Whenever clean distractors carry higher contextual probability than prior-locked counterfactual answers at threshold $\tau$, that threshold incurs $\mathrm{FNR}_{\mathrm{cf}}(\tau) + \mathrm{FPR}_{\mathrm{cln}}(\tau) \ge 1$ (and if this stochastic dominance holds across all $\tau$, no threshold escapes the floor).
\end{proposition}

Soft single-model weighting hits a parallel wall (Appendix~\ref{app:proofs}): constant-$\alpha$ \textsc{CAD} fails whenever clean distractors require a smaller $\alpha$ than counterfactual overrides (Proposition~\ref{prop:soft_cad}), while \textsc{AdaCAD} \citep{wang2025adacad} sets $\alpha(c,x)$ to the Jensen--Shannon divergence (\textsc{JSD}) between $p_L(\cdot \mid c, x)$ and $p_L(\cdot \mid x)$, driving $\alpha \to 0$ precisely when deep prior lock keeps the two distributions close (Corollary~\ref{cor:adacad_jsd}). These bounds govern plausibility-masked ($\tau>0$) and fixed-$\alpha$ self-contrast; raising an unmasked lift threshold can tighten closed-set guardrails at $100\%$ $L(x)$ cost, yet fails in open-vocabulary generation (\S\ref{sec:freeform_exp}).

Empirically, evaluating Eq.~\eqref{eq:error_floor} at $\tau{=}0.20$ on prior-locked \textsc{FaithEval-CF} misses against \textsc{Rep Algebra} clean distractors yields conditional error floors strictly above $1$ across every strongly locked model: $1.29$ on \texttt{Qwen3-14B}, $1.44$ on \texttt{Qwen3-8B}, $1.32$ on \texttt{Llama-3.1-8B}, and $1.67$ on \texttt{Qwen3-32B} (and $1.08$ on \texttt{Qwen4-35B-A3B}, where only $n{=}7$ clean distractors clear the lift gate, yielding milder single-model guardrail drops in \S\ref{sec:closed_exp}). Raising $\tau$ from $0$ to $0.20$ cuts \texttt{Qwen3-14B}'s \textsc{FaithEval-CF} gain by $81.6\%$ ($+33.2 \to +6.1\,\pp$), yet \texttt{Llama-3.1-8B} \textsc{Rep Algebra} still loses $-27.3\,\pp$ ($-33.7\,\pp$ under relative masking).

\subsection{Open-Vocabulary Preamble and EOS Self-Subtraction}
In open-vocabulary generation ($\mathcal{Y} = \mathcal{V}$, $|\mathcal{V}| > 10^5$), subtracting $\log p_L(w \mid x)$ in Eq.~\eqref{eq:cad_score} triggers two vocabulary-level failure modes that survive plausibility masking. First, context-deictic discourse preambles $w \in \Vpre$ (\texttt{``Based''}, \texttt{``According''}, \texttt{``Context''}) rarely start a context-free reply ($p_L(w \mid x) \to 0^+$), creating a denominator singularity in $\DeltaL$. Second, stop tokens remain probable without context, so self-subtraction suppresses stopping.

\begin{proposition}[Open-Vocabulary Preamble Hijacking]
\label{prop:preamble}
Under Eq.~\eqref{eq:cad_score} with $\alpha > 0$, a competing token $w \in \mathcal{V}$ overtakes a target token $y^*$ if and only if
\begin{equation}
  \log \frac{p_L(y^* \mid c, x)}{p_L(w \mid c, x)}
  \;<\; \frac{\alpha}{1+\alpha}\,\log \frac{p_L(y^* \mid x)}{p_L(w \mid x)}.
  \label{eq:preamble_hijack}
\end{equation}
\begin{enumerate}
  \item For a discourse preamble $w \in \Vpre$, letting $p_L(w \mid x) \to 0^+$ satisfies Eq.~\eqref{eq:preamble_hijack} even inside $\mathcal{M}_L(\tau)$ whenever $p_L(w \mid c, x) \ge \tau$. Because the right-hand side grows with $p_L(y^* \mid x)$, clean factual RAG ($p_L(y^* \mid x) = \Theta(1)$) is more vulnerable than counterfactual RAG, and long-context dilution widens the hijacking region.
  \item If overrides are restricted to greedy outputs $\{y_L, y_S\}$ without evaluating $\DeltaL$ over $\mathcal{V}$, any preamble with $p_S(w \mid c, x) < p_S(y^* \mid c, x)$ is excluded uniformly in $p_L(w \mid x)$, bounding added preamble rate by $\Pr(y_S \in \Vpre, y_L \notin \Vpre)$.
\end{enumerate}
\end{proposition}

\begin{corollary}[EOS/Newline Self-Subtraction Under \textsc{APC}]
\label{cor:eos_suppress}
Applying Eq.~\eqref{eq:preamble_hijack} after generating a complete answer prefix $y_{<t}$, with $y^* = y_{\mathrm{eos}}$ (a stop or newline token) and a plausible continuation $w_{\mathrm{cont}} \in \mathcal{M}_L(\tau)$, shows that $w_{\mathrm{cont}}$ displaces $y_{\mathrm{eos}}$ whenever the context-free prior favors stopping ($p_L(y_{\mathrm{eos}} \mid x, y_{<t}) \gg p_L(w_{\mathrm{cont}} \mid x, y_{<t})$). Subtracting context-free logits therefore appends verbose continuations that break strict exact match even at $0.0\%$ preambles and under \textsc{APC}$(0.1)$, whereas greedy deferral $\hat{y} \in \{y_L, y_S\}$ never subtracts context-free logits over $\mathcal{V}$ (\S\ref{sec:freeform_exp}).
\end{corollary}

\section{Method: \textsc{WitnessRoute}}
\label{sec:method}

\begin{figure*}[t]
  \centering
  \includegraphics[width=\textwidth]{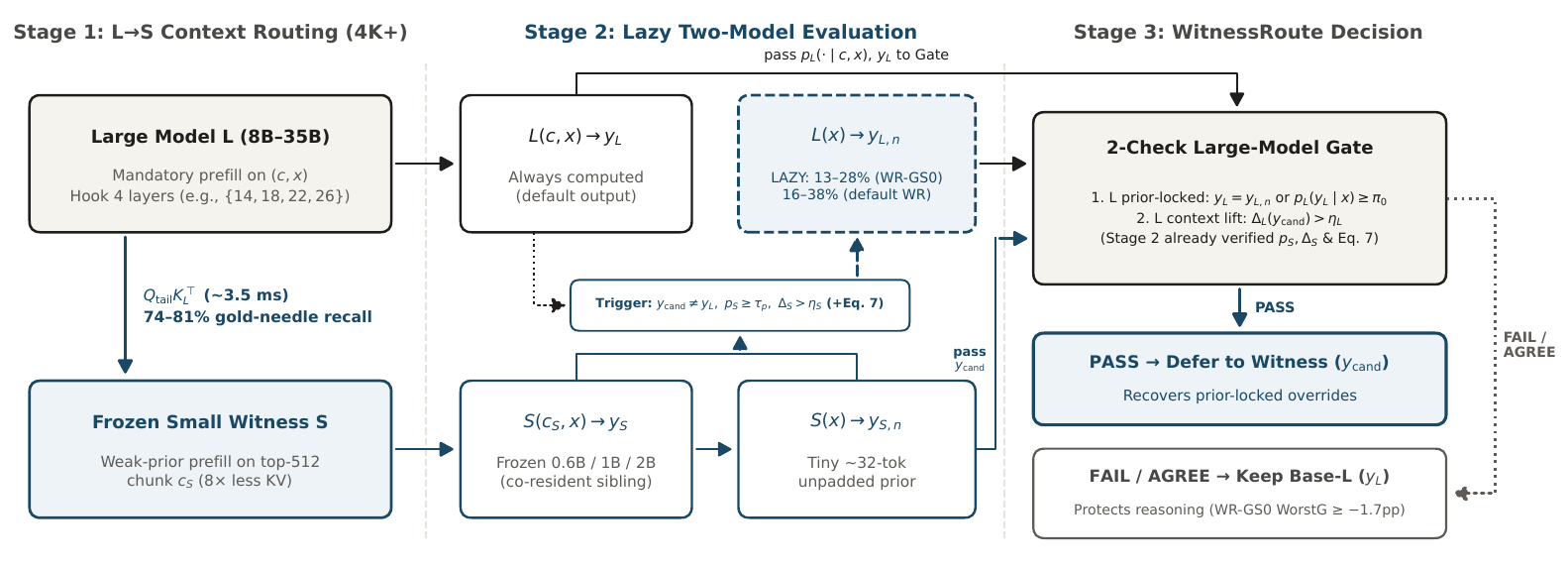}
  \caption{\textbf{\textsc{WitnessRoute} Pipeline.} \textbf{(Left)} At long context ($T_c\ge 2\text{K}$), hooking four mid-upper layers during $L$'s mandatory prefill ($\le 0.0052\%$ FLOPs, zero extra $L$ pass) routes a top-512 working set $c_S$ to $S$ ($74$--$81\%$ needle recall across 8B and 32B). \textbf{(Center)} Lazy two-model evaluation: $S(c_S,x)$ runs alongside $L(c,x)$ at short context ($c_S{=}c$) or immediately after 4K routing, while unpadded $L(x)$ executes \emph{only} on the $13$--$28\%$ (\textsc{WR-GS0}) or $16$--$38\%$ (default \textsc{WR}) of inputs where $S$ triggers a plausible disagreement. \textbf{(Right)} Two-check large-model gate defers to $y_{\mathrm{cand}}$ only when $L$ is prior-locked and assigns contextual lift $\DeltaL(y_{\mathrm{cand}})>\eta_L$.}
  \label{fig:fig2}
\end{figure*}

\subsection{Two-Judge Lazy Deferral}
Section~\ref{sec:diagnosis} points to an asymmetric decoding architecture: default to the large model $L$ to protect reasoning, run a frozen same-tokenizer small sibling $S$ as a weak-prior witness, and evaluate $L$'s context-free pass $L(x)$ \emph{lazily} only when $S$ signals a credible disagreement (Figure~\ref{fig:fig2}, Algorithm~\ref{alg:witnessroute}). We assume $L$ and $S$ share a tokenizer so token IDs and lifts align directly; cross-tokenizer alignment is left to future work.

\paragraph{Why Asymmetric Two-Judge Gating Is Necessary.}
Simpler decoding alternatives fail along predictable axes. Single-model masking on $p_L$ alone hits the error floor in Proposition~\ref{prop:catch22}, while dynamic single-model scaling (\textsc{AdaCAD}) attenuates under deep prior lock (Corollary~\ref{cor:adacad_jsd}). Using $S$ naively fails in reverse: unconditional deferral to $S$ drops $-39.1\,\pp$ on reasoning guardrails, and continuous cross-scale logit blending (\textsc{Soft-Blend}, \S\ref{sec:setup}) injects small-model noise into multi-step math reasoning (\S\ref{sec:freeform_exp}) and extreme-gap guardrails. Learned routers and trained specialist drafts (\textsc{RouteLLM}, \textsc{SFAD}) require preference or routing data. Decoupling the two judges---giving weak-prior plausibility to $S$ while keeping prior-lock and contextual-lift veto in $L$---avoids both failure modes without training.

\paragraph{Two-Stage Lazy Gate and Prior-Agreement Guard (\textsc{WR-GS0}).}
On closed-set tasks, $S$ nominates its top-lift candidate $y_{\mathrm{cand}} = \arg\max_y \DeltaS(y)$; in open-vocabulary generation, $S$ nominates its greedy token $y_{\mathrm{cand}} = y_S$ to preserve Proposition~\ref{prop:preamble}(2). \textsc{WitnessRoute} then applies a two-stage lazy gate:
\begin{align}
  \text{Trigger } L(x)\colon\;\;
    & y_{\mathrm{cand}} \neq y_L,\;\; \DeltaS(y_{\mathrm{cand}}) > \eta_S, \notag \\
    & \text{and}\;\; p_S(y_{\mathrm{cand}} \mid c_S, x) \ge \tau_p; \label{eq:ewit} \\[3pt]
  \text{Defer}\colon\;\;
    & p_L(y_L \mid x) \ge \pi_0,\;\; \DeltaL(y_{\mathrm{cand}}) > \eta_L, \label{eq:defer}
\end{align}
returning $y_L$ whenever either stage fails, where $c_S{=}c$ at short context (or the routed 512-token working set at $T_c \ge 2\text{K}$) and $\rho \in [0,1]$ denotes the empirical rate at which Eq.~\eqref{eq:ewit} triggers $L(x)$. On closed-set tasks, we fix default thresholds $\tau_p{=}0.30$, $\eta_S{=}0.05$, $\pi_0{=}0.85$, and $\eta_L{=}2.5$ (or parameter-free rank-lock $y_L{=}y_{L,n}$ in place of $\pi_0$); we also evaluate the simpler ablation \textbf{\textsc{WitnessRoute-Greedy}}, which omits $S(x)$ and triggers on greedy disagreement $y_S \neq y_L$ at $\eta_L{=}1.5$. Requiring $p_S(y_{\mathrm{cand}} \mid c_S, x) \ge \tau_p$ stops $S$ itself from self-subtracting on clean reasoning prompts (unguarded $\arg\max \DeltaS$ drops \texttt{Llama-3.2-1B} \textsc{Rep Algebra} from $94.0\%$ to $62.0\%$). On binary spaces ($|\mathcal{Y}|=2$), $p_L(y_{\mathrm{cand}} \mid c, x) \le 0.5$ and $\DeltaL(y_{\mathrm{cand}}) > 2.5$ already imply $p_L(y_L \mid x) > 0.9589$, so $\pi_0$ acts primarily on multi-choice and open-vocabulary tasks.

At extreme scale gaps ($>40\times$, e.g., \texttt{0.6B}$\to$\texttt{32B}), adversarial few-shot contexts such as \textsc{Hindsight Neglect} can mislead $S$ while $L$ resists ($98.1\%$ vs.\ $13.7\%$). Under genuine memory conflict, $S$ holds a weaker prior favoring $y_L$ over the novel counterfactual $y_{\mathrm{cand}}$; under adversarial reversal, $S$ has no prior preference for $y_L$. Conjoining the zero-parameter prior-agreement condition
\begin{equation}
  p_S(y_L \mid x) \;>\; p_S(y_{\mathrm{cand}} \mid x)
  \label{eq:gs0}
\end{equation}
to the witness trigger Eq.~\eqref{eq:ewit} defines \textbf{\textsc{WR-GS0}}, adding zero forward passes and blocking adversarial handovers before $L(x)$ is invoked.

\begin{algorithm}[t]
\caption{\textsc{WitnessRoute} (Closed-Set \& Open-Vocab)}
\label{alg:witnessroute}
\begin{algorithmic}[1]
\REQUIRE Target $L$, frozen sibling $S$, context $c$ (length $T_c$), query $x$, max steps $T_g$, routing budget $B{=}512$.
\STATE Run $L(c,x)$; if $T_c \ge 2\text{K}$, hook 4 mid-upper layers for trailing queries $Q_{\mathrm{tail}}$ and keys $K_L$.
\STATE \textbf{if} $T_c \ge 2\text{K}$ \textbf{then} $c_S \leftarrow \textsc{RouteTopB}(Q_{\mathrm{tail}}, K_L, c, B)$ (Eq.~\eqref{eq:routetopb}) \textbf{else} $c_S \leftarrow c$.
\STATE Run $S(c_S,x)$ and $S(x)$; initialize lazy cache $\mathcal{K}_{L,n}\leftarrow\varnothing$.
\FOR{$t = 0, \dots, T_g - 1$}
  \STATE $y_L \leftarrow \arg\max_y p_L(y \mid c, x, y_{<t})$;\; $y_S \leftarrow \arg\max_y p_S(y \mid c_S, x, y_{<t})$.
  \STATE $y_{\mathrm{cand}} \leftarrow \arg\max_y \DeltaS(y)$ (closed-set, on $c_S$) or $y_S$ (open-vocab).
  \STATE Check trigger Eq.~\eqref{eq:ewit} (+ Eq.~\eqref{eq:gs0} for \textsc{WR-GS0}; Eq.~\eqref{eq:open_trig} for open-vocab, \S\ref{sec:open_vocab_4k}).
  \IF{witness trigger fires}
    \STATE \textbf{Lazy $L(x)$:} materialize or catch up unpadded $\mathcal{K}_{L,n}$ on $(x,y_{<t})$.
    \STATE \textbf{if} deferral gate Eq.~\eqref{eq:defer} (or Eq.~\eqref{eq:open_def} in \S\ref{sec:open_vocab_4k}) holds \textbf{then} $y_t \leftarrow y_{\mathrm{cand}}$ \textbf{else} $y_t \leftarrow y_L$.
  \ELSE
    \STATE $y_t\leftarrow y_L$ \hfill $\triangleright$ Fast path: zero $L(x)$ call
  \ENDIF
  \STATE Stop on EOS/newline; advance active KV caches with $y_t$ (deferring $\mathcal{K}_{L,n}$ until triggered).
\ENDFOR
\end{algorithmic}
\end{algorithm}

\subsection{Breaking the Plausibility Floor and Safe Abstention}
\begin{proposition}[Tail Recovery and Shared-Prior Abstention]
\label{prop:resolution}
Suppose $L$ is prior-locked onto $y_L \neq y^*$ with $\DeltaL(y^*) > \eta_L$, yet $p_L(y^* \mid c, x) < \tau$ (or $p_L(y^* \mid c, x) / \max_{y'} p_L(y' \mid c, x) < \tau$), so single-model masking misses $y^*$ (Proposition~\ref{prop:catch22}).
\begin{enumerate}
  \item \textbf{Tail recovery (closed-set):} Whenever $S$ assigns $y^*$ contextual support above $\tau_p$ ($y_{\mathrm{cand}} = y^*$, $p_S(y^* \mid c, x) \ge \tau_p$, and $\DeltaS(y^*) > \eta_S$, plus $p_S(y_L \mid x) > p_S(y^* \mid x)$ under \textsc{WR-GS0}; or greedy $y_S = y^*$ under \textsc{WitnessRoute-Greedy}), deferral recovers $y^*$ for arbitrarily small $p_L(y^* \mid c, x) \in (0, \tau)$ while invoking $L(x)$ only at the witness trigger rate $\rho$.
  \item \textbf{Shared-prior abstention:} Conversely, if $S$ shares the same strong prior trap with $p_S(y_L \mid c, x) > 1 - \tau_p$, then every competing candidate $y \neq y_L$ has $p_S(y \mid c, x) < \tau_p$ for any label space $|\mathcal{Y}| \ge 2$; closed-set \textsc{WitnessRoute} (and greedy nomination whenever $y_S = y_L$) therefore abstains deterministically to $y_L$ ($+0.0\,\pp$) with zero $L(x)$ calls.
\end{enumerate}
\end{proposition}

Appendix~\ref{app:proofs} expresses both regimes in log-odds margins (Lemma~\ref{lem:conservation}) and proves Proposition~\ref{prop:resolution}. Empirically, on prior-locked \textsc{FaithEval-CF} ($n{=}1{,}117$), switching plausibility evaluation from $L$ to $S$ raises the median contextual probability of $y^*$ by $47.7\times$ ($0.011 \to 0.524$; $113\times$ on \texttt{Qwen3-14B}). Conversely, on \textsc{Pattern Suppress} ($n{=}400$), where $S$ shares the repetition trap ($0.0\%$ standalone accuracy), \textsc{WitnessRoute} abstains with $+0.0\,\pp$ accuracy change across primary pairs while \textsc{WR-GS0} holds rejected $L(x)$ checks to $\le 5.0\%$ on 10 of 11 pairs (versus $0.0$--$32.3\%$ without Eq.~\eqref{eq:gs0}, including $11.0$--$32.3\%$ on 7 of 11 pairs; Appendix Table~\ref{tab:all11_gs0}).

\subsection{Open-Vocabulary Execution and 4K Attention Routing}
\label{sec:open_vocab_4k}

\paragraph{Open-Vocabulary Greedy Gating.}
In open-vocabulary decoding (\S\ref{sec:freeform_exp}), greedy nomination $y_{\mathrm{cand}} = y_S$ eliminates $\DeltaS$ denominator singularities and removes $\tau_p$ while preserving Proposition~\ref{prop:preamble}(2) and Corollary~\ref{cor:eos_suppress}. Because open-vocabulary probability mass spreads across subwords and surface variants, we lower the prior-lock floor $\pi_0^{\mathrm{ov}}$ (paired with rank-lock $y_L = y_{L,n}$), require a relative lift margin $\delta_L$ over $y_L$, and optionally cap $p_S(y_L \mid x) < \bar{\pi}_S$ to trim unnecessary $L(x)$ calls. At step $t$ (conditioning on prefix $y_{<t}$), Eqs.~\eqref{eq:ewit}--\eqref{eq:defer} take the open-vocabulary form:
\begin{align}
  \text{Trigger } L(x)\colon\;
    & y_S \neq y_L,\; y_S \neq y_{S,n},\; \DeltaS(y_S) > \eta_S^{\mathrm{ov}}, \notag \\
    & p_S(y_L \mid x) < \bar{\pi}_S, \;\; \text{and Eq.~\eqref{eq:gs0}}; \label{eq:open_trig} \\[3pt]
  \text{Defer}\colon\;
    & (y_L = y_{L,n} \;\lor\; p_L(y_L \mid x) \ge \pi_0^{\mathrm{ov}}), \notag \\
    & \text{and}\;\; \DeltaL(y_S) > \max\bigl(\eta_L^{\mathrm{ov}},\; \DeltaL(y_L) + \delta_L\bigr), \label{eq:open_def}
\end{align}
with fixed defaults $\eta_S^{\mathrm{ov}}{=}0.8$, $\bar{\pi}_S{=}0.60$, $\pi_0^{\mathrm{ov}}{=}0.35$, $\eta_L^{\mathrm{ov}}{=}1.0$, and $\delta_L{=}1.0$ across all open-vocabulary models and tasks.

\paragraph{Zero-Extra-Pass 4K Attention Routing.}
At 4K context, sub-1B witnesses suffer needle dilution (unrouted \texttt{Qwen3-0.6B} drops to $20\%$ conflict / $28\%$ clean on 4K \textsc{Long-NQ}). Rather than running an extra pass or external retriever, we hook four evenly spaced mid-upper layers $\mathcal{L}$ spanning $38\%$--$81\%$ of $L$'s depth during $L$'s mandatory prefill (exact layer indices per architecture in Appendix~\ref{app:systems}). Using head dimension $d_h$, RoPE-rotated trailing $q_{\mathrm{tail}}{=}24$ query tokens $Q_{\mathrm{tail}}^{(\ell)}$, and GQA-expanded cached keys $K_L^{(\ell)}$ at each layer $\ell \in \mathcal{L}$, \textsc{RouteTopB} averages causally masked attention (mask $M_{\mathrm{causal}, i}$ for query position $i$) over all $H_q$ heads and trailing queries and sums mass over each passage chunk's exact token span $[s_j, e_j)$:
\begin{equation}
  \begin{aligned}
    a_k = \sum_{\ell \in \mathcal{L}} \frac{1}{H_q q_{\mathrm{tail}}} \sum_{h=1}^{H_q}\sum_{i=1}^{q_{\mathrm{tail}}}
      \operatorname{softmax}\!\Bigl(&\frac{Q_{\mathrm{tail},h,i}^{(\ell)}(K_{L,h}^{(\ell)})^\top}{\sqrt{d_h}} \\
      &+ M_{\mathrm{causal}, i}\Bigr)_k,
  \end{aligned}
  \label{eq:routetopb}
\end{equation}
scoring chunk $j$ by $\sum_{k=s_j}^{e_j-1} a_k$, greedily packing top-scoring chunks within budget $B{=}512$ tokens, and restoring original document order to form $c_S$ while $L$ keeps the full 4K prompt. This achieves $74$--$81\%$ gold-needle recall across 8B and 32B. By Theorem~\ref{thm:compute} (Appendix~\ref{app:proofs}), four-layer routing adds at most $0.0052\%$ of $L$'s prefill FLOPs, speeds up \texttt{0.6B} prefill $11.5\times$, cuts $S$'s KV memory $8\times$, and keeps total 4K FLOPs within $1.008\times$--$1.022\times$ of \textsc{Base-L} (Appendix Table~\ref{tab:flops}).

\section{Experiments}
\label{sec:experiments}

\subsection{Experimental Setup}
\label{sec:setup}

We structure evaluation around three diagnostic axes---closed-set frontier and scaling, open-vocabulary and 4K clean-RAG preservation, and end-to-end 4K latency/VRAM---running strictly training-free baselines on identical inference backends (leaving preference-trained \textsc{SFAD} \citep{chen2026sfad} to \S\ref{sec:related}; exact checkpoints, software versions, and scoring details appear in Appendix~\ref{app:systems}).

\paragraph{Models and Benchmarks.}
Our closed-set suite spans four primary $S \to L$ pairs across three model families ($4.5\times$--$23.3\times$ ratios: \texttt{Qwen3} \texttt{0.6B}$\to$\texttt{8B/14B} \citep{qwen32025}, \texttt{Llama-3} \texttt{1B}$\to$\texttt{8B} \citep{dubey2024llama3}, \texttt{Gemma-2} \texttt{2B}$\to$\texttt{9B} \citep{team2024gemma2}), expanded to 11 pairs ($77$ settings, $3{,}979$ items/pair) with intermediate witnesses (\texttt{1.7B}, \texttt{3B}), dense \texttt{Qwen3-32B}, and sparse MoE+\textsc{PLE} \texttt{Qwen4-35B-A3B} (\texttt{Qwen3.5} \texttt{0.8B/2B}$\to$\texttt{35B}; \citep{qwen42026,qwen352026}). Seven tasks split into three \textbf{Guardrails} (\textsc{LogiQA-Std} \citep{liu2020logiqa}, \textsc{Rep Algebra}, \textsc{Hindsight Neglect} \citep{mckenzie2023inverse}) and four \textbf{Overrides}: prior-lock \textsc{FaithEval-CF} \citep{ming2025faitheval} and \textsc{MemoTrap} \citep{mckenzie2023inverse}, moderate-prior \textsc{Redefine}, and shared-prior \textsc{Pattern Suppress}. We report percentage-point deltas vs.\ \textsc{Base-L}: mean guardrail (\texttt{Guard}), worst single guardrail (\texttt{WorstG}), prior-lock override average (\texttt{WPA}), macro \texttt{All}, and task-equal context-free call rate (\texttt{$L(x)$\%}). Our open-vocabulary suites evaluate newline-stopped decoding across \texttt{Qwen3-8B/32B}, \texttt{Llama-3.1-8B}, and \texttt{Qwen4-35B-A3B} on 2-shot \textsc{NQ-Swap} \citep{longpre2021entity}, 4K \textsc{Long-NQ}, 1--3 hop \textsc{ConFiQA} \citep{bi2024contextdpo}, unanswerable/inconsistent \textsc{FaithEval-UN/IN}, and 512-token \textsc{GSM8K} chain-of-thought (\textsc{CoT}; \citep{cobbe2021gsm8k}).

\paragraph{Baselines and Variants.}
We compare \textsc{Base-L}, standalone \textsc{Proxy-S}, \textsc{CAD-L} \citep{shi2024cad}, \textsc{CAD+APC}$(0.1)$ \citep{li2023cd} (plus prompt-frame-matched \textsc{CAD-Frame+APC}), \textsc{AdaCAD-L} \citep{wang2025adacad}, \textsc{NWCAD-2Stage} \citep{tao2026nwcad}, retrieval-head \textsc{DeCoRe} \citep{gema2025decore}, \textsc{JSD}-adapted \textsc{ARR} \citep{jiang2026arr}, and single-model lift-threshold \textsc{PureL}$(\tau, \eta_L)$ (overriding to $\arg\max_{y \in \mathcal{M}_L(\tau)} \DeltaL(y)$ when $p_L(y_L \mid x) \ge \pi_0$ and $\DeltaL > \eta_L$; unmasked $\tau{=}0$, or open-vocabulary \textsc{PureL+APC}$(0.1)$ with relative masking). Alongside \textsc{WitnessRoute}, \textsc{WR-GS0}, and \textsc{WitnessRoute-Greedy} (\S\ref{sec:method}), we test continuous additive \textsc{Soft-Blend} (adding JSD-scaled $\DeltaS$ to $L$'s logits; Appendix~\ref{app:systems}). Stars ($*$) mark 95\% paired bootstrap CIs excluding $0$, paired with exact two-sided McNemar $p$-values.

\subsection{Breaking the Closed-Set Catch-22 Across Families and Frontier Scales}
\label{sec:closed_exp}

\begin{figure*}[t]
  \centering
  \includegraphics[width=\textwidth]{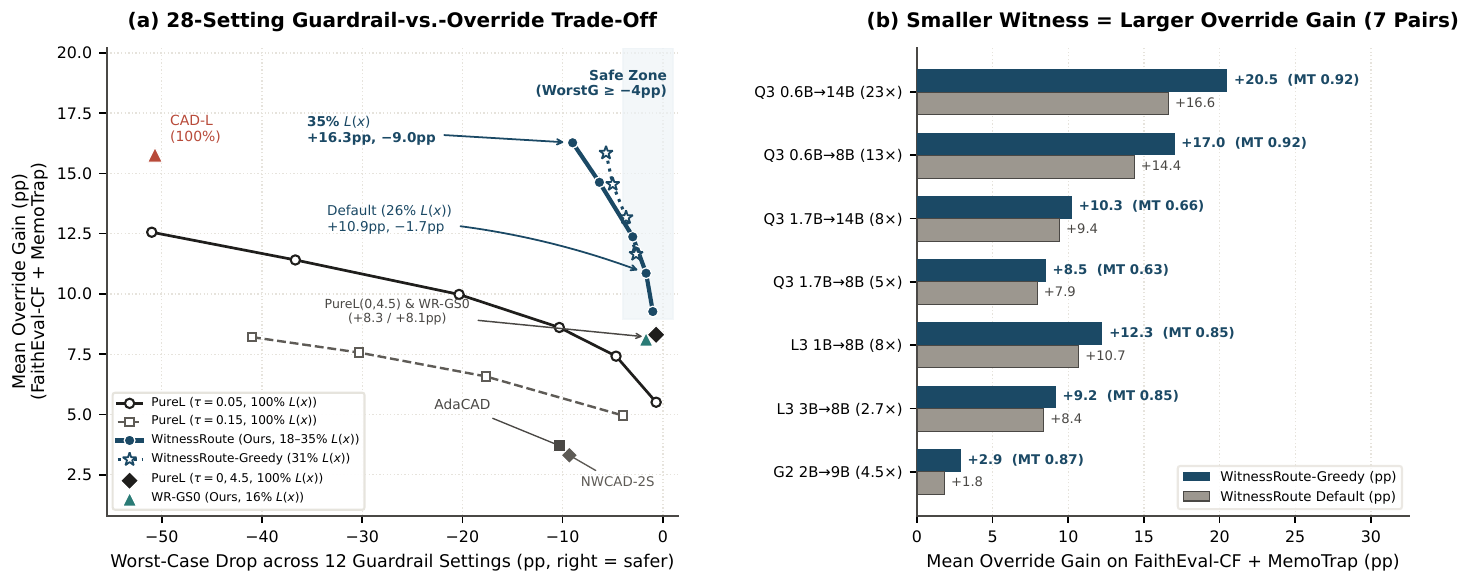}
  \caption{\textbf{28-Setting Guardrail--Override Trade-Off and Witness-Size Scaling.} \textbf{(a)} Worst guardrail drop (\texttt{WorstG}) vs.\ mean prior-lock override gain (\texttt{WPA}) across 28 primary settings, including unmasked \textsc{PureL}$(\tau{=}0, 4.5)$ and guarded \textsc{WR-GS0}. \textsc{WitnessRoute} variants (\textsc{WR-GS0}, default \textsc{WR}, and \textsc{WR-Greedy}) span $16$--$35\%$ $L(x)$ calls vs.\ $100\%$ for single-model rules. \textbf{(b)} 7-pair scale matrix spanning within-family witness ladders (\texttt{Qwen3} \texttt{0.6B}/\texttt{1.7B} and \texttt{Llama-3} \texttt{1B}/\texttt{3B}) plus \texttt{Gemma-2} (\texttt{MT} = \textsc{MemoTrap} witness AUROC): enlarging the witness shrinks override recovery in both families.}
  \label{fig:fig3}
\end{figure*}

Table~\ref{tab:main_closed} and Figure~\ref{fig:fig3}a evaluate whether two-judge lazy deferral shifts the closed-set guardrail--override frontier across model families, witness sizes, and frontier 32B/35B architectures.

\begin{table*}[t]
\centering
\caption{\textbf{Unified Closed-Set Results Across 3 Primary Families (28 Settings), Dense \texttt{Qwen3-32B}, 2026 MoE+\textsc{PLE} \texttt{Qwen4-35B-A3B}, and 6-Model / 42-Setting Aggregates} ($\Delta\,\pp$ vs.\ \textsc{Base-L}, $p_L(y_L \mid x) \ge 0.85$; task-equal \texttt{$L(x)$\%}, with primary item-weighted rates $28.5\%$ \textsc{WitnessRoute} and $18.1\%$ \textsc{WR-GS0}). Bold marks the best value per column within each cohort among tight-safety methods ($\texttt{WorstG}\ge -1.7\,\pp$ in that cohort, excluding standalone \textsc{Proxy-S} on \texttt{$L(x)$\%}). \textsc{WR-GS0} holds tight safety across all cohorts while cutting $L(x)$ calls $3.8\times$--$6.2\times$; full 11-pair breakdowns appear in Appendices~\ref{app:full21}--\ref{app:scale_full}.}
\label{tab:main_closed}
\small
\setlength{\tabcolsep}{3.6pt}
\resizebox{\textwidth}{!}{%
\begin{tabular}{@{}llrrrrrr@{}}
\toprule
\textbf{Cohort} & \textbf{Method} & \textbf{Guard $\uparrow$} & \textbf{WorstG $\uparrow$} & \textbf{WPA $\uparrow$} & \textbf{PatS $\uparrow$} & \textbf{All $\uparrow$} & \textbf{$L(x)$\% $\downarrow$} \\
\midrule
\multirow{7}{*}{\shortstack[l]{\textbf{Primary 3 Families}\\{\scriptsize 4 pairs $\times$ 7 tasks}\\{\scriptsize (28 settings)}}}
 & \textsc{Proxy-S} (standalone) & $-8.62$ & $-39.05$ & $+20.62$ & $-15.38$ & $+0.68$ & $0.0\%$ \\
 & \textsc{CAD-L} \citep{shi2024cad} & $-3.91$ & $-50.67$ & $+15.79$ & $+39.56$ & $+10.83$ & $100.0\%$ \\
 & \textsc{AdaCAD-L} / \textsc{NWCAD-2Stage} & $-0.43 / -0.77$ & $-10.33 / -9.33$ & $+3.71 / +3.51$ & $+9.00 / +7.19$ & $+3.03 / +2.12$ & $100.0\%$ \\
 & \textsc{PureL} ($\tau{=}.05$ / $\tau{=}0, \eta_L{=}3.5$) & $-0.39 / -0.50$ & $-4.67 / -4.67$ & $+7.42 / +12.25$ & $+10.69 / +10.88$ & $+3.89 / +5.25$ & $100.0\%$ \\
 & \textsc{PureL} (unmasked $\tau{=}0, \eta_L{=}4.5$) & $\mathbf{-0.04}$ & $\mathbf{-0.67}$ & $+8.31$ & $\mathbf{+5.44}$ & $\mathbf{+3.14}$ & $100.0\%$ \\
 & \textbf{\textsc{WitnessRoute}} (Default $.30, 2.5$) & $-0.10$ & $-1.67$ & $\mathbf{+10.86}$ & $+0.00$ & $+3.12$ & $26.2\%$ \\
 & \textbf{\textsc{WR-GS0}} ($.30, 2.5$, Eq.~\eqref{eq:gs0}) & $-0.15$ & $-1.67$ & $+8.12$ & $+0.00$ & $+2.31$ & $\mathbf{16.0\%}$ \\
\midrule
\multirow{4}{*}{\shortstack[l]{\textbf{\texttt{0.6B $\to$ Qwen3-32B}}\\{\scriptsize Dense ($53\times$)}\\{\scriptsize (\texttt{1.7B} in App.\ Tab.~\ref{tab:all11_gs0})}}}
 & \textsc{CAD-L} / \textsc{AdaCAD-L} & $-13.15 / -1.49$ & $-29.67 / -4.00$ & $+20.69 / +5.18$ & $+19.00 / +9.00$ & $+4.24 / +2.66$ & $100.0\%$ \\
 & \textsc{PureL} ($\tau{=}.05, \eta_L{=}1.5$ / $3.5$) & $-9.42 / -0.11$ & $-16.67 / -0.32$ & $+19.21 / +8.64$ & $+15.00 / \mathbf{+4.25}$ & $+5.42 / +3.10$ & $100.0\%$ \\
 & \textsc{PureL} (unmasked $\tau{=}0, 3.5$ / $4.5$) & $-0.11 / \mathbf{+0.00}$ & $-0.32 / \mathbf{+0.00}$ & $\mathbf{+11.28} / +6.29$ & $\mathbf{+4.25} / +0.25$ & $\mathbf{+3.86} / +1.83$ & $100.0\%$ \\
 & \textbf{\textsc{WR}} / \textbf{\textsc{WR-GS0}} (\texttt{0.6B}) & $-2.01 / -0.42$ & $-6.03 / -1.27$ & $+12.76 / +9.24$ & $+0.00 / +0.00$ & $+2.96 / +2.64$ & $37.6 / \mathbf{18.9\%}$ \\
\midrule
\multirow{4}{*}{\shortstack[l]{\textbf{\texttt{Q3.5-2B $\to$ Q4-35B}}\\{\scriptsize MoE+\textsc{PLE} ($17.5\times$)}\\{\scriptsize (unpadded $b{=}1$)}}}
 & \textsc{CAD-L} / \textsc{AdaCAD-L} & $-1.28 / -0.41$ & $-6.30 / -1.54$ & $+28.53 / +7.63$ & $+56.50 / \mathbf{+22.25}$ & $+18.39 / +6.01$ & $100.0\%$ \\
 & \textsc{PureL} ($\tau{=}.05, \eta_L{=}1.5$ / $3.5$) & $-0.70 / -0.26$ & $-2.00 / -0.77$ & $+25.15 / +15.53$ & $+48.75 / +11.25$ & $+15.96 / +5.94$ & $100.0\%$ \\
 & \textsc{PureL} (unmasked $\tau{=}0, 3.5$ / $4.5$) & $-0.46 / -0.36$ & $-1.38 / -1.08$ & $\mathbf{+20.25} / +13.18$ & $+11.25 / +1.00$ & $\mathbf{+7.19} / +3.76$ & $100.0\%$ \\
 & \textbf{\textsc{WR}} / \textbf{\textsc{WR-GS0}} (Default $.30, 2.5$) & $-0.05 / \mathbf{+0.00}$ & $-0.15 / \mathbf{+0.00}$ & $+17.79 / +14.80$ & $+0.00 / +0.00$ & $+5.38 / +4.55$ & $22.2 / \mathbf{16.2\%}$ \\
\midrule
\multirow{4}{*}{\shortstack[l]{\textbf{6-Model / 42-Set}\\{\scriptsize (Primary + \texttt{0.6B}$\to$\texttt{32B},}\\{\scriptsize \texttt{2B}$\to$\texttt{35B})}}}
 & \textsc{CAD-L} / \textsc{AdaCAD-L} & $-5.01 / -0.60$ & $-50.67 / -10.33$ & $+18.73 / +4.61$ & $+38.96 / +11.21$ & $+10.99 / +3.46$ & $100.0\%$ \\
 & \textsc{PureL} ($\tau{=}0.05, \eta_L{=}3.5$) & $-0.32$ & $-4.67$ & $+8.98$ & $+9.71$ & $+4.10$ & $100.0\%$ \\
 & \textsc{PureL} (unmasked $\tau{=}0, 3.5$ / $4.5$) & $-0.43 / \mathbf{-0.09}$ & $-4.67 / \mathbf{-1.08}$ & $+13.42 / +8.78$ & $+9.83 / \mathbf{+3.83}$ & $+5.34 / \mathbf{+3.02}$ & $100.0\%$ \\
 & \textbf{\textsc{WR}} / \textbf{\textsc{WR-GS0}} ($.30, 2.5$) & $-0.41 / -0.17$ & $-6.03 / -1.67$ & $+12.33 / \mathbf{+9.42}$ & $+0.00 / +0.00$ & $+3.47 / +2.74$ & $27.4 / \mathbf{16.5\%}$ \\
\bottomrule
\end{tabular}}
\end{table*}

\paragraph{Guardrail--Override Frontier Across Three Families.}
Across 28 primary settings (per-task breakdown in Appendix Table~\ref{tab:full21}), standalone \textsc{Proxy-S} attains $+20.62\,\pp$ \texttt{WPA} at $-39.05\,\pp$ \texttt{WorstG}, confirming that selective deferral is essential. Single-model \textsc{AdaCAD-L} and \textsc{NWCAD-2Stage} lose $-9.33$ to $-10.33\,\pp$ \texttt{WorstG} while recovering only $+3.51$--$3.71\,\pp$ \texttt{WPA}, and masked \textsc{PureL}$(0.05, 3.5)$ reaches $+7.42\,\pp$ at $-4.67\,\pp$ \texttt{WorstG}. Default \textsc{WitnessRoute} recovers $+10.86\,\pp$ \texttt{WPA} ($+14.4$--$16.6\,\pp$ on \texttt{Qwen3}, $+10.7\,\pp$ on \texttt{Llama-3}) at $-1.67\,\pp$ \texttt{WorstG} and $26.2\%$ $L(x)$ calls, while \textsc{WitnessRoute-Greedy} reaches $+13.18\,\pp$ at $-3.67\,\pp$ \texttt{WorstG}. Unguarded \textsc{CAD-L} ($-50.67\,\pp$ \texttt{WorstG}) achieves higher macro \texttt{All} via shared-prior \textsc{Pattern Suppress} ($+39.56\,\pp$), where witnesses abstain safely (\S\ref{sec:limits}).

\paragraph{Causal Witness Scaling and Transfer Boundaries.}
Enlarging $S$ while holding $L$ fixed should restore parametric inertia and shrink override recovery; Figure~\ref{fig:fig3}b confirms this in both \texttt{Qwen3} and \texttt{Llama-3}. Swapping \texttt{0.6B} for \texttt{1.7B} on \texttt{Qwen3-14B} cuts \textsc{MemoTrap} witness AUROC from $0.92$ to $0.66$ and halves greedy \texttt{WPA} ($+20.5 \to +10.3\,\pp$); swapping \texttt{1B} for \texttt{3B} on \texttt{Llama-3.1-8B} lowers default \texttt{WPA} ($+10.7 \to +8.4\,\pp$) while tightening \texttt{WorstG} ($-1.67 \to -0.33\,\pp$). Three cross-family and baseline boundaries stand out (Appendix Tables~\ref{tab:lofo}--\ref{tab:decore_arr}): \texttt{Gemma-2}'s logit soft-capping at $30.0$ \citep{team2024gemma2} compresses contextual lift, holding default \texttt{WPA} to $+1.81\,\pp$ until recalibrated to $\eta_L{=}0.1$ ($+6.46\,\pp$); under 3-fold Leave-One-Family-Out (LOFO) validation, held-out \texttt{Qwen3} and \texttt{Gemma-2} recover $(0.30, 2.5)$ cleanly whereas held-out \texttt{Llama-3} drops $-6.0\,\pp$ on \textsc{Rep Algebra} ($-5.0\,\pp$ with \textsc{WR-GS0}); and on \texttt{Qwen3-8B}, closed-set \textsc{DeCoRe} yields negative \texttt{WPA} ($-0.84/-1.26\,\pp$) while \textsc{JSD}-adapted \textsc{ARR} reaches $+3.45/+5.13\,\pp$ (vs.\ $+14.35/+17.03\,\pp$ for \textsc{WitnessRoute}).

\paragraph{Scaling to 32B Dense and Sparse MoE+\textsc{PLE}.}
The lower blocks of Table~\ref{tab:main_closed} (and Appendix Figure~\ref{fig:fig5}, Tables~\ref{tab:all11_gs0}--\ref{tab:full_32b_q4}) test dense \texttt{Qwen3-32B} and sparse MoE+\textsc{PLE} \texttt{Qwen4-35B-A3B}. Inverse scaling persists on \texttt{Qwen4-35B-A3B} against $17.5\times$-smaller \texttt{Qwen3.5-2B} on four of seven tasks, including \textsc{FaithEval-CF} ($60.7\%$ vs.\ $66.5\%$) and \textsc{MemoTrap} ($42.9\%$ vs.\ $65.1\%$; \texttt{0.8B} reaches $78.2\%$). At the $53\times$ \texttt{0.6B}$\to$\texttt{32B} gap, \texttt{32B} resists adversarial \textsc{Hindsight Neglect} ($98.1\%$) while \texttt{0.6B} fails ($13.7\%$), causing default \textsc{WR} to lose $-6.03\,\pp$; adding Eq.~\eqref{eq:gs0} (\textsc{WR-GS0}) cuts that drop to $-1.27\,\pp$, halves $L(x)$ calls ($37.6\% \to 18.9\%$), and holds $\texttt{WorstG}\ge -1.67\,\pp$ across all 11 pairs ($+0.00\,\pp$ on \texttt{Qwen4-35B}).

Comparing against unmasked \textsc{PureL} clarifies the closed-set boundary. At universal tight safety ($\texttt{WorstG}\ge -1.7\,\pp$), zero-witness \textsc{PureL}$(0, 4.5)$ matches or slightly edges \textsc{WR-GS0} on primary pairs ($+8.31$ vs.\ $+8.12\,\pp$ \texttt{WPA}) and across the 11-pair mean ($+9.55$ vs.\ $+8.96\,\pp$, winning 6/11 pairs), while lower thresholds like \textsc{PureL}$(0.05, 1.5)$ lead on \texttt{Qwen4-35B} ($+25.2\,\pp$) at the cost of collapsing \texttt{32B} ($-16.7\,\pp$) or \texttt{Llama-3} ($-51.0\,\pp$). On closed-set tasks, \textsc{WR-GS0}'s advantage over \textsc{PureL}$(0, 4.5)$ is thus $6.1\times$ fewer $L(x)$ calls ($16.5\%$ vs.\ $100\%$) and stronger frontier-scale recovery ($+9.24$ vs.\ $+6.29\,\pp$ on \texttt{32B}; $+14.80$ vs.\ $+13.18\,\pp$ on \texttt{Qwen4-35B}). In open-vocabulary generation, however, unmasked lift maximization breaks down and single-model plausibility masks still degrade clean RAG, shifting the central test from closed-set override accuracy to clean-RAG preservation.

\subsection{Open-Vocabulary QA, 4K Routing, and EOS Self-Subtraction}
\label{sec:freeform_exp}

Moving from closed-set classification to open-vocabulary generation ($\mathcal{Y} = \mathcal{V}$) exposes two distinct failure modes of single-model self-contrast (Table~\ref{tab:freeform_main}, Figure~\ref{fig:fig4}a--c; full splits in Appendix Tables~\ref{tab:ablation_freeform}--\ref{tab:fixed_nqswap}). Unmasked \textsc{PureL}$(\tau{=}0)$ collapses by $-18.0/-29.6\,\pp^*$ on raw 32B and $-6.0/-25.6\,\pp^*$ on \texttt{Qwen4-35B} Chat \textsc{NQ-Swap} (while \textsc{CAD-L} drops $-40.8\,\pp^*$ on raw 32B clean; Appendix Table~\ref{tab:freeform_scale_full}), and adding \textsc{APC}$(0.1)$ still leaves \textsc{PureL+APC} down $-9.2\,\pp^*$ on \texttt{Llama-3} clean \textsc{NQ-Swap} and $-6.7$ to $-10.0\,\pp^*$ across \texttt{Llama-3} \textsc{ConFiQA} (Appendix Table~\ref{tab:freeform_full}).

\begin{table*}[t]
\centering
\caption{\textbf{Open-Vocabulary, 4K Long-Context, Multi-Hop \textsc{ConFiQA} (Both \texttt{Qwen3-8B} and \texttt{Llama-3.1-8B}), and Synthesis-Floor QA} (newline-stopped \texttt{EM\%}; \texttt{cf}/\texttt{cln} denote conflict/clean splits; $n{=}250$/split on \textsc{NQ-Swap}, $n{=}100$/split on 4K \textsc{Long-NQ}, $n{=}150$/split on \textsc{ConFiQA}, $n{=}300$ on \textsc{FaithEval-IN}). Bold marks best \texttt{cf}/\texttt{cln} EM per row (SDPA controls marked $^\ddagger$ use separate same-backend \textsc{Base-L} baselines noted below). Single-model \textsc{CAD+APC}$(0.1)$ and \textsc{NWCAD-2Stage} degrade clean RAG across 8B, 35B, and 4K splits and crash \texttt{Llama-3} \textsc{ConFiQA} strict EM via EOS self-subtraction (absent on \texttt{Qwen3-8B} \textsc{ConFiQA}, where single-model baselines edge out \textsc{WR-GS0}). $*$ denotes 95\% paired bootstrap CI excluding $0$ vs.\ same-backend \textsc{Base-L}; complete per-split tables appear in Appendix~\ref{app:systems}.}
\label{tab:freeform_main}
\small
\setlength{\tabcolsep}{3.3pt}
\resizebox{\textwidth}{!}{%
\begin{tabular}{@{}lrrrrrrr@{}}
\toprule
\textbf{Suite / Model ($S \to L$)} & \textsc{Base-L} & \textsc{CAD-L} & \textsc{CAD+APC} & \textsc{AdaCAD} & \textsc{NWCAD-2S} & \textsc{Soft-Blend} & \textbf{\textsc{WR-GS0}} \\
\midrule
\multicolumn{8}{@{}l}{\textit{Short-Context NQ-Swap 2-Shot (\textup{\texttt{sub\_conflict}} / \textup{\texttt{org\_clean}} \textup{\texttt{EM\%}} $\uparrow$, $n{=}250$ each)}} \\
\texttt{Q3 0.6B$\to$8B}                      & $65.6 / \mathbf{74.4}$ & $28.0^* / 12.4^*$ & $66.4 / 69.6^*$ & $65.2 / 66.8^*$ & $66.4 / 70.4^*$ & $\mathbf{68.8} / 72.8$ & $66.8 / \mathbf{74.4}$ \\
\texttt{L3 1B$\to$8B} ($0\%$ Pre)          & $57.6 / 71.6$ & $40.0^* / 25.2^*$ & $52.8 / 59.2^*$ & $57.6 / 69.2$ & $54.0 / 64.8^*$ & $\mathbf{60.8} / 69.6$ & $59.2 / \mathbf{72.0}$ \\
\texttt{Q3 1.7B$\to$32B} (Chat)$^\ddagger$ & $68.0 / \mathbf{71.6}$ & $68.8 / 66.0^*$ & $69.6^\ddagger / 72.0^\ddagger$ & $\mathbf{72.0^*} / 70.8$ & $69.6^\ddagger / 72.4^\ddagger$ & $65.6 / 68.4$ & $69.2 / \mathbf{71.6}$ \\
\texttt{Q3.5 2B$\to$Q4-35B} (Chat, $0\%$ Pre) & $59.2 / \mathbf{71.2}$ & $52.4^* / 43.2^*$ & $61.6 / 64.4^*$ & $63.2^* / 67.2^*$ & $61.6 / 68.4$ & $\mathbf{66.8^*} / 69.6$ & $61.6^* / 69.6^*$ \\
\midrule
\multicolumn{8}{@{}l}{\textit{Long-NQ 4096 with 4-Layer Attention Routing (\textup{\texttt{cf}} / \textup{\texttt{cln}} \textup{\texttt{EM\%}} $\uparrow$, $n{=}100$ each; recall $74$--$81\%$)}} \\
\texttt{Q3 0.6B$\to$8B} 4K                 & $42.0 / \mathbf{61.0}$ & $22.0^* / 12.0^*$ & $35.0 / 45.0^*$ & $34.0 / 45.0^*$ & --- & $\mathbf{46.0} / 58.0$ & $45.0 / \mathbf{61.0}$ \\
\texttt{L3 1B$\to$8B} 4K$^\ddagger$        & $52.0 / \mathbf{73.0}$ & $35.0^* / 34.0^*$ & $55.0^\ddagger / 58.0^{*\ddagger}$ & $54.0 / 72.0$ & $\mathbf{56.0^\ddagger} / 60.0^{*\ddagger}$ & $49.0 / 68.0$ & $55.0 / 72.0$ \\
\texttt{Q3 1.7B$\to$32B} 4K Chat           & $55.0 / 68.0$ & --- & $54.0 / 63.0$ & $\mathbf{56.0} / 61.0^*$ & --- & --- & $\mathbf{56.0} / \mathbf{69.0}$ \\
\midrule
\multicolumn{8}{@{}l}{\textit{Multi-Hop ConFiQA: Model-Dependent EOS Self-Subtraction (Modified / Original \textup{\texttt{EM\%}} $\uparrow$, $n{=}150$ each; \textup{\texttt{MR}} in App.\ Table~\ref{tab:freeform_full})}} \\
\texttt{L3-8B ConFiQA-QA} (Sub: \textsc{APC} $80{\to}86\%$) & $71.3 / \mathbf{76.7}$ & $32.0^* / 26.0^*$ & $57.3^* / 64.0^*$ & $70.7 / 75.3$ & $56.0^* / 70.0^*$ & --- & $\mathbf{72.0} / \mathbf{76.7}$ \\
\texttt{L3-8B ConFiQA-MC} (Sub: \textsc{APC} $45{\to}57\%$) & $\mathbf{26.7} / \mathbf{50.7}$ & $11.3^* / 22.0^*$ & $14.0^* / 49.3$ & $\mathbf{26.7} / 50.0$ & $23.3 / \mathbf{50.7}$ & --- & $\mathbf{26.7} / \mathbf{50.7}$ \\
\texttt{Q3-8B ConFiQA-QA} (1-hop, no EOS drop) & $76.7 / \mathbf{77.3}$ & $48.0^* / 28.7^*$ & $78.7 / 76.7$ & $76.7 / 72.0^*$ & $78.7 / 76.7$ & $\mathbf{80.0} / 76.7$ & $78.0 / \mathbf{77.3}$ \\
\texttt{Q3-8B ConFiQA-MC} (3-hop, no EOS drop) & $56.0 / 69.3$ & $32.0^* / 40.0^*$ & $60.0 / 69.3$ & $\mathbf{61.3} / 69.3$ & $60.7 / 70.0$ & $\mathbf{61.3} / \mathbf{71.3}$ & $59.3 / 70.7$ \\
\midrule
\multicolumn{8}{@{}l}{\textit{Multi-Document Synthesis Floor (\textup{\texttt{Qwen3-8B}}, $n{=}300$, Clean No-Echo\% $\uparrow$ / Echo\% $\downarrow$)}} \\
\textsc{FaithEval-IN} (\texttt{0.6B} $= 2.0\%$) & $21.7 / 0.0$ & $\mathbf{61.3} / 18.0$ & $42.0^* / 0.0$ & $41.3^* / 0.0$ & $40.0^* / 0.0$ & $31.3^* / 0.0$ & $21.3 / 0.0$ \\
\bottomrule
\end{tabular}}
\vspace{1pt}
\parbox{\textwidth}{\footnotesize $^\ddagger$Same-backend SDPA controls: on \texttt{32B} Chat, \textsc{Base-L} is $68.4/72.4\%$ ($451\,\text{ms}$; \textsc{APC}/\textsc{NWCAD} run at $826$--$832\,\text{ms}$, $1.84\times$); on \texttt{L3-8B 4K}, \textsc{Base-L} is $50.0/70.0\%$ (so \textsc{CAD+APC} drops $-12.0\,\pp^*$ and \textsc{NWCAD-2S} drops $-10.0\,\pp^*$). Complete \textsc{ConFiQA-MR}, \textsc{FaithEval-UN}, \textsc{PureL+APC}, and \textsc{WR} rows appear in Appendix Tables~\ref{tab:freeform_full}--\ref{tab:freeform_scale_full}.}
\end{table*}

\begin{figure*}[t]
  \centering
  \includegraphics[width=0.98\textwidth]{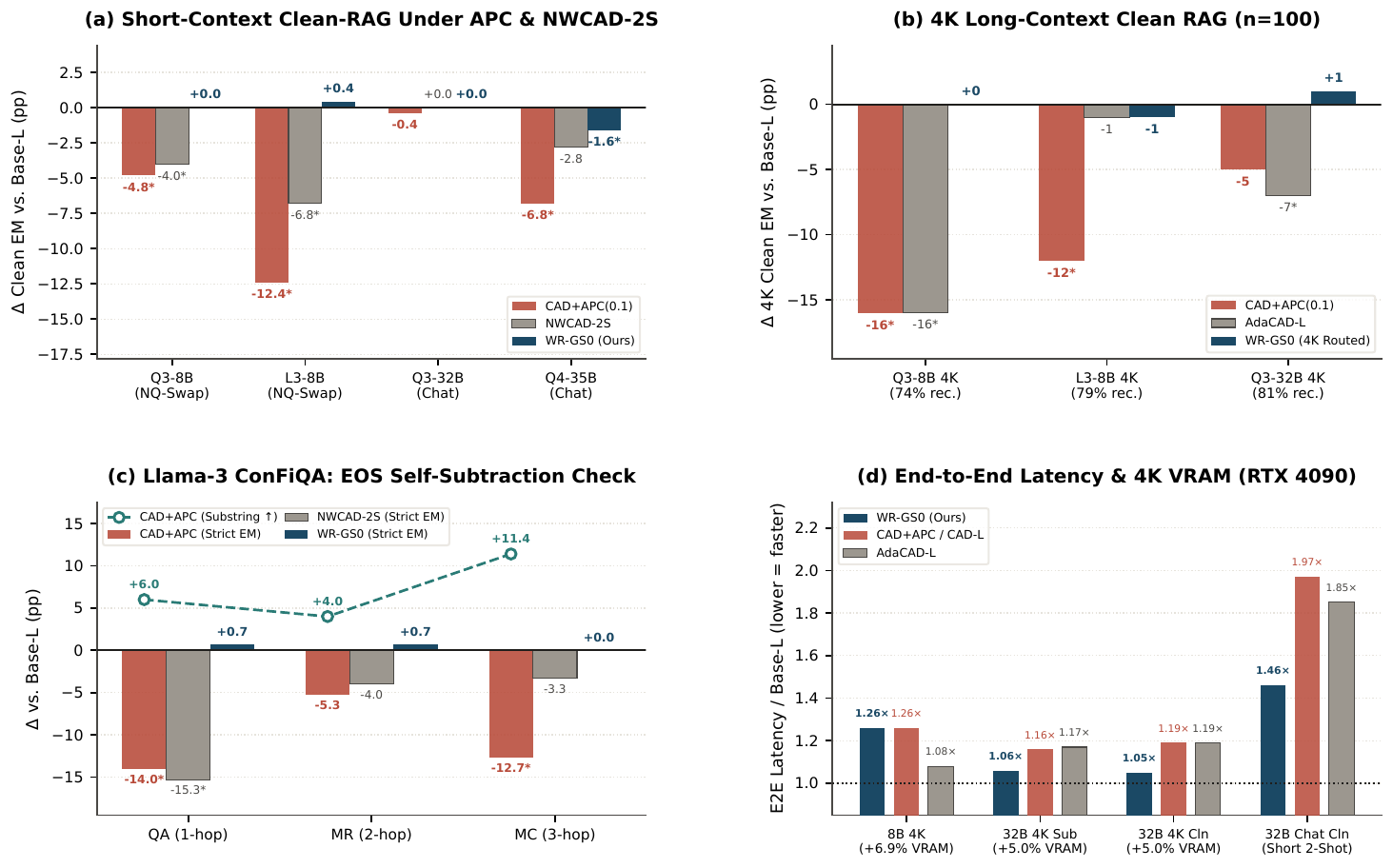}
  \caption{\textbf{Short-Context and 4K Clean-RAG Preservation, EOS Self-Subtraction, and End-to-End Latency/VRAM.} \textbf{(a)} Short-context clean-RAG $\Delta$EM across all four target models: \textsc{CAD+APC}$(0.1)$ and \textsc{NWCAD-2Stage} degrade clean RAG on 8B and 35B while stabilizing only on short \texttt{32B} Chat. \textbf{(b)} 4K \textsc{Long-NQ} clean RAG ($n{=}100$, consistent \textsc{CAD+APC} vs.\ \textsc{AdaCAD} vs.\ \textsc{WR-GS0} across all three models; \textsc{NWCAD-2S} loses $-10\,\pp^*$ on \texttt{L3-8B 4K} in Table~\ref{tab:freeform_main}). \textbf{(c)} EOS self-subtraction on \texttt{Llama-3.1-8B} \textsc{ConFiQA}: \textsc{CAD+APC} and \textsc{NWCAD-2S} drop strict EM ($-3.3$ to $-15.3\,\pp$) even as substring recall rises ($+4.0$ to $+11.4\,\pp$). \textbf{(d)} End-to-end latency ratios vs.\ \textsc{Base-L} and 4K peak VRAM on RTX 4090: \textsc{WR-GS0} beats serial \textsc{CAD+APC}/\textsc{AdaCAD} at 32B 4K ($1.09\times$--$1.14\times$ faster; $1.35\times$ vs.\ \textsc{CAD-L} on short chat) at $+5.0\%$ VRAM, while at 8B 4K eager dispatch ties \textsc{CAD+APC} ($1.26\times$) behind \textsc{AdaCAD} ($1.08\times$, which loses $-16\,\pp^*$ clean EM).}
  \label{fig:fig4}
\end{figure*}

\paragraph{Clean-RAG Preservation and Model-Dependent EOS Self-Subtraction.}
On short-context \textsc{NQ-Swap}, \textsc{APC}$(0.1)$ curbs \texttt{Qwen3-8B} preambles ($17.2\% \to 3.2\%$), yet \textsc{CAD+APC} still loses $-4.8\,\pp^*$ ($p{=}0.023$; $-4.4\,\pp^*$ at $\alpha{=}0.5$) and \textsc{NWCAD-2Stage} drops $-4.0\,\pp^*$ ($p{=}0.041$). Even at $0.0\%$ preambles, \textsc{CAD+APC} loses $-12.4\,\pp^*$ ($p{<}10^{-4}$) on \texttt{Llama-3.1-8B} (\textsc{CAD-Frame+APC} $-9.2\,\pp^*$; \textsc{NWCAD-2Stage} $-6.8\,\pp^*$) and $-6.8\,\pp^*$ ($p{=}0.0009$) on \texttt{Qwen4-35B} Chat. Only short matched-chat \texttt{Qwen3-32B} stays flat under \textsc{APC}$(0.1)$, at $1.84\times$ latency. On multi-hop \textsc{ConFiQA} (Figure~\ref{fig:fig4}c), EOS self-subtraction (Corollary~\ref{cor:eos_suppress}) is model-dependent: on \texttt{Llama-3.1-8B}, \textsc{CAD+APC} and \textsc{NWCAD-2Stage} drop strict \textsc{EM} by $-12.7$ to $-15.3\,\pp^*$ on \texttt{QA} and \texttt{MC} \emph{even as substring recall rises} ($80 \to 86\%$ and $45 \to 57\%$). On \texttt{Qwen3-8B} \textsc{ConFiQA}, by contrast, EOS collapse does not occur and \textsc{CAD+APC}/\textsc{NWCAD-2Stage} slightly edge out \textsc{WR-GS0} on all three modified splits (while \textsc{AdaCAD} also avoids the \texttt{Llama-3} drop).

Across these suites, \textsc{WR-GS0} preserves clean accuracy on \texttt{Qwen3-8B}, \texttt{Llama-3.1-8B}, \texttt{Qwen3-32B} Chat, and all six \texttt{Llama-3} \textsc{ConFiQA} splits (within $-0.7\,\pp$), with only a $-1.6\,\pp^*$ clean shift on \texttt{Qwen4-35B} ($+5.2\,\pp$ safer than \textsc{CAD+APC}). On multi-document \textsc{FaithEval-IN}, where \texttt{0.6B} scores $2.0\%$, \textsc{WR-GS0} abstains safely ($21.3\%$ vs.\ $21.7\%$) while \textsc{CAD+APC} ($42.0\%$) and \textsc{NWCAD-2Stage} ($40.0\%$) lead. Hard \textsc{WR-GS0}'s single-split conflict gains over \textsc{Base-L} remain modest ($+0.0$ to $+3.3\,\pp$, significant only on \texttt{Qwen4-35B} Chat at $+2.4\,\pp^*$ alongside the $-1.6\,\pp^*$ clean shift, with $p \ge 0.125$ on the remaining splits), reflecting strong \textsc{Base-L} open-vocab baselines ($55$--$77\%$) and conservative greedy gating. Omitting Eq.~\eqref{eq:gs0} lets plain \textsc{WR} reach starred conflict gains on \texttt{32B} Raw ($66.0^*/70.0$), \texttt{32B} Chat ($70.0^*/71.2$), and \texttt{Qwen3-8B} \textsc{ConFiQA-MC} ($60.0^*/70.0$) at higher $L(x)$ rates (Appendix Tables~\ref{tab:freeform_full}--\ref{tab:freeform_scale_full}).

\paragraph{4K Context Routing and Auxiliary Robustness.}
At 4K context (\textsc{Long-NQ 4096}, Figure~\ref{fig:fig4}b), attention dilution amplifies clean-RAG drops: \textsc{CAD+APC} loses $-16.0\,\pp^*$ ($p{=}10^{-4}$) on \texttt{Qwen3-8B}, $-12.0\,\pp^*$ ($p{=}0.0075$) on \texttt{Llama-3.1-8B}, and $-5.0\,\pp$ on \texttt{Qwen3-32B}, while \textsc{AdaCAD} drops $-16.0\,\pp^*$ on \texttt{Qwen3-8B} and $-7.0\,\pp^*$ ($p{=}0.016$) on \texttt{32B} (\textsc{NWCAD-2Stage} loses $-10.0\,\pp^*$ on \texttt{Llama-3-8B}). Routing a 512-token working set via Eq.~\eqref{eq:routetopb} ($74$--$81\%$ gold-needle recall) preserves clean \textsc{EM} across all three models ($+0.0/-1.0/+1.0\,\pp$, $+8.0\,\pp^*$ above \textsc{AdaCAD} at 32B) with $+1.0$--$3.0\,\pp$ conflict gains. Appendix Tables~\ref{tab:ablation_freeform}--\ref{tab:freeform_scale_full} verify $3\times$ threshold invariance ($0.0\,\pp$ clean drop across 12 runs; dropping $p_S(y_L \mid x) < \bar{\pi}_S$ adds $+0.4\,\pp$ on \texttt{Qwen3-8B}), \texttt{unsup}/\textsc{FaithEval-UN} parity, and 512-token \textsc{GSM8K} \textsc{CoT} safety (avoiding \textsc{Soft-Blend}'s $-12.5\,\pp^*$ drop on \texttt{Llama-3.1-8B}, $p{=}0.031$).

\subsection{End-to-End 4K Latency and Peak Memory}
\label{sec:systems}

Figure~\ref{fig:fig4}d reports end-to-end KV-cached latency and peak VRAM on RTX 4090 against serial \textsc{Base-L}, \textsc{CAD+APC}, and \textsc{AdaCAD} (exact per-split 4K latency/VRAM, FLOPs, FA2 eager decode, and synthetic prefill profiles appear in Appendix Tables~\ref{tab:systems_4k_rtx4090}--\ref{tab:systems_wall}).

At 32B 4K (\texttt{1.7B}$\to$\texttt{Qwen3-32B} on $4\times$ RTX 4090, $21$--$25\%$ lazy verification), compute dominates dispatch and \textsc{WR-GS0} beats serial single-model baselines end-to-end. Including 4K prefill, four-layer routing, 512-token witness prefill, and lazy $L(x)$ checks, \textsc{WR-GS0} adds $+2.9$--$3.0\%$ to median time-to-first-token (TTFT: $1890$--$1937\,\text{ms}$ vs.\ $1835$--$1882\,\text{ms}$ for \textsc{Base-L}, faster than $1924$--$1975\,\text{ms}$ for \textsc{CAD+APC}/\textsc{AdaCAD}) and $+4.9$--$6.4\%$ to total latency ($2276$--$2290\,\text{ms}$), running $1.09\times$--$1.13\times$ faster than \textsc{CAD+APC} and $1.10\times$--$1.14\times$ faster than \textsc{AdaCAD}. On short matched-chat 32B \textsc{NQ-Swap}, \textsc{WR-GS0} runs $1.27\times$--$1.47\times$ faster than \textsc{AdaCAD} and $1.35\times$--$1.58\times$ faster than \textsc{CAD-L} (Appendix Table~\ref{tab:freeform_scale_full}). Co-residing the witness adds $+3.21\,\text{GB}$ ($+5.0\%$, $67.91$ vs.\ $64.70\,\text{GB}$) at 32B 4K and $+1.11\,\text{GB}$ ($+6.9\%$, $17.30$ vs.\ $16.19\,\text{GB}$) at 8B 4K.

At 8B 4K ($B{=}1$ eager PyTorch on RTX 4090), two-model Python dispatch offsets lazy savings: \textsc{WR-GS0} ties serial \textsc{CAD+APC} ($785.5$ vs.\ $789.3\,\text{ms}$, $1.26\times$ \textsc{Base-L}) while trailing \textsc{AdaCAD} ($672.1\,\text{ms}$, $1.08\times$, which avoids dual-model dispatch but loses $-16.0\,\pp^*$ clean \textsc{EM}). Unpadded serial \textsc{CAD} also matches 4K-routed \textsc{WitnessRoute} in 4K FLOPs ($1.017\times$--$1.018\times$ vs.\ $1.008\times$--$1.022\times$); CUDA-Graph 8B decode, batched-$B{=}2$ decode comparisons, and ragged $B{>}1$ serving caveats are detailed in \S\ref{sec:limits} and Appendix~\ref{app:systems}.

\section{Operating Regimes and Limitations}
\label{sec:limits}

Synthesizing Sections~\ref{sec:closed_exp}--\ref{sec:systems} via context-free prior-lock rates ($L$ vs.\ $S$, across three primary family pairs, $3 \times 3{,}979 = 11{,}937$ items) partitions deployment into four operating regimes:
\begin{enumerate}
  \item \emph{Severe prior-lock asymmetric (\textup{\textsc{FaithEval-CF}} $40.1\%$ vs.\ $6.3\%$; \textup{\textsc{MemoTrap}} $57.7\%$ vs.\ $35.5\%$; clean-preserving RAG):} \textsc{WitnessRoute} recovers $+10.7$--$17.8\,\pp$ closed-set override across \texttt{Qwen3}, \texttt{Llama-3}, and \texttt{Qwen4}, while \textsc{WR-GS0} holds worst guardrail drops within $-1.7\,\pp$ across all 11 pairs and preserves clean 8B/32B 4K RAG where \textsc{CAD+APC}, \textsc{NWCAD-2Stage}, and \textsc{AdaCAD} regress.
  \item \emph{Moderate-prior non-tail (\textup{\textsc{Redefine}} $21.4\%$ vs.\ $9.7\%$):} On $L$-miss/$S$-hit items, median $p_L(y^* \mid c, x) = 0.38$--$0.44$ lies outside the Catch-22 tail, so single-model \textsc{PureL}$(\tau{=}0.05, 3.5)$ ($+2.88\,\pp$) beats conservative \textsc{WitnessRoute} ($+0.44\,\pp$).
  \item \emph{Shared-prior trap (\textup{\textsc{Pattern Suppress}} $69.2\%$ vs.\ $57.5\%$, standalone $S{=}0.0\%$):} Per Proposition~\ref{prop:resolution}(2), \textsc{WitnessRoute} and \textsc{WR-GS0} abstain safely ($+0.0\,\pp$, $\le 5.0\%$ rejected $L(x)$ checks on 10/11 pairs under \textsc{WR-GS0}); resolving shared traps requires single-model contrast.
  \item \emph{Multi-document synthesis floor (\textup{\textsc{FaithEval-IN}}, \textup{\texttt{0.6B}} $=2.0\%$):} When the witness cannot synthesize multi-document contradictions, \textsc{WR-GS0} abstains safely ($21.3\%$ vs.\ $21.7\%$ \textsc{Base-L}) while \textsc{CAD+APC}$(0.1)$ ($42.0\%$) and \textsc{NWCAD-2Stage} ($40.0\%$) lead cleanly.
\end{enumerate}

\paragraph{Limitations.}
Empirically, single-split open-vocabulary conflict gains for hard \textsc{WR-GS0} remain modest ($+0.0$--$3.3\,\pp$, significant only on \texttt{Qwen4-35B} Chat at $+2.4\,\pp^*$ alongside a $-1.6\,\pp^*$ clean shift, with $p \ge 0.125$ on remaining splits). Testing EOS/newline-exempt single-model contrast ($\DeltaL(y_{\mathrm{eos}}){=}0$), open-vocabulary \textsc{DeCoRe}, and official power-family \textsc{ARR} remains important future work. On closed-set tasks, zero-witness unmasked \textsc{PureL}$(\tau{=}0, 4.5)$ matches \textsc{WR-GS0}'s accuracy at $100\%$ $L(x)$ calls, while raw-logit thresholds under-trigger on soft-capped \texttt{Gemma-2} without calibration and breach guardrails on held-out \texttt{Llama-3} LOFO when tuned on low-distractor families. Architecturally, \textsc{WitnessRoute} requires a shared-tokenizer sibling, and 32B speedups compare against serial \textsc{CAD}/\textsc{AdaCAD}. Pairing unpadded prefill with batched-$B{=}2$ decode would narrow the $1.09\times$--$1.14\times$ 32B 4K gap, and CUDA-Graph 8B decode, ragged $B{>}1$ serving, and $70\text{B}+$ 4K routing remain open systems work.

\section{Related Work}
\label{sec:related}

\paragraph{Context-Faithful Decoding and Post-Training Alignment.}
Prompting methods \citep{zhou2023contextfaithful} nudge adherence without modifying logits yet remain vulnerable to strong priors, whereas preference-aligned post-training such as \textsc{Context-DPO} \citep{bi2024contextdpo} updates target weights and is orthogonal to training-free decoding on frozen models. Single-model contrastive decoders---\textsc{CAD} \citep{shi2024cad}, \textsc{AdaCAD} \citep{wang2025adacad}, \textsc{NWCAD} \citep{tao2026nwcad}, \textsc{DoLa} \citep{chuang2024dola}, and conflict-aware power-family decoding \citep{jiang2026arr}---operate solely on $L$'s own distributions; context-free-prior variants remain bounded by Propositions~\ref{prop:catch22}--\ref{prop:preamble}, \ref{prop:soft_cad}, and Corollaries~\ref{cor:eos_suppress}, \ref{cor:adacad_jsd}. \textsc{DeCoRe} \citep{gema2025decore} contrasts against retrieval-head-masked contextual passes at two full contextual passes and white-box head calibration, yielding negative closed-set recovery on \texttt{Qwen3-8B}.

\paragraph{Cross-Scale Steering and Model Cascades.}
Cross-scale logit differences originate in Contrastive Decoding \citep{li2023cd}, \textsc{Proxy-Tuning} \citep{liu2024proxytuning}, and \textsc{CoSteer} \citep{lv2025costeer} (which omits contextual target logits for privacy and falls to $9$--$12\%$ on \textsc{NQ-Swap}, Appendix Table~\ref{tab:fixed_nqswap}), while \textsc{SFAD} \citep{chen2026sfad} DPO-trains a specialist draft. Rather than training or continuously blending an amateur model, \textsc{WitnessRoute} exploits within-task failure-mode role reversal to gate deferral lazily. Supervised \emph{Small $\to$ Large} cascades such as \textsc{RouteLLM} \citep{ong2025routellm}, \textsc{AutoMix} \citep{aggarwal2024automix}, and harm-aware \textsc{Signed Rescue Routing} \citep{wang2026srr} train routers to escalate hard queries upward; \textsc{WitnessRoute} is structurally dual, executing training-free \emph{Large $\to$ Small} deferral when large-model memory locks out contradicting evidence.

\section{Conclusion}
\label{sec:conclusion}

Single-model context-aware decoding hits a structural wall under strong priors: memorized confidence invalidates the large model's plausibility filter and triggers EOS self-subtraction on clean RAG. Separating the two failure modes across two judges---a frozen small sibling witnessing plausible overrides and the large model's contextual lift guarding reasoning---breaks this Catch-22 without training. Across three model families, dense 32B, and sparse MoE+\textsc{PLE} 35B, \textsc{WR-GS0} matches unmasked \textsc{PureL} closed-set accuracy at $3.8\times$--$6.2\times$ fewer context-free passes, safeguards clean 8B/32B 4K RAG, lowers 32B latency below serial \textsc{CAD}/\textsc{AdaCAD}, and abstains cleanly at shared-prior or synthesis boundaries.

\setlength{\bibsep}{1.0pt plus 0.2pt}
\bibliographystyle{plainnat}
{\small\bibliography{references}}

\clearpage
\appendix
\onecolumn

\section{Complete Theoretical Statements and Proofs}
\label{app:proofs}

\paragraph{Proof Notation.}
For compact proofs below, we write $\pLc(y) \coloneqq p_L(y \mid c, x)$, $\pLn(y) \coloneqq p_L(y \mid x)$, $\pSc(y) \coloneqq p_S(y \mid c, x)$, $\pSn(y) \coloneqq p_S(y \mid x)$, and $\ell_{M,\cdot}(y) \coloneqq \log p_{M,\cdot}(y)$ for $M \in \{L, S\}$. We also denote the context-free prior gap $G_M^{(0)}(y_1, y_2) \coloneqq \log\frac{p_{M,n}(y_1)}{p_{M,n}(y_2)}$, post-context residual gap $G_M(y_1, y_2) \coloneqq \log\frac{p_{M,c}(y_1)}{p_{M,c}(y_2)}$, relative contextual responsiveness $R_M(y_2, y_1) \coloneqq \Delta_M(y_2) - \Delta_M(y_1)$, and relative probability $r_L(y) \coloneqq \pLc(y) / \max_{y'} \pLc(y')$.

\begin{lemma}[Log-Odds Conservation and Probability Ceilings]
\label{lem:conservation}
For every $M\in\{L,S\}$ and $y_1 \neq y_2 \in \mathcal{Y}$:
\begin{align}
  G_M(y_1,y_2) &= G_M^{(0)}(y_1,y_2) - R_M(y_2,y_1), \label{eq:conservation}\\
  p_{M,c}(y_2) &\le \frac{1}{1 + e^{G_M(y_1,y_2)}}, \label{eq:abs_ceil}\\
  \frac{p_{M,c}(y_2)}{\max_{y'\in\mathcal{Y}} p_{M,c}(y')} &\le e^{-G_M(y_1,y_2)}. \label{eq:rel_ceil}
\end{align}
Equalities hold iff $p_{M,c}(y_1)+p_{M,c}(y_2)=1$ in \eqref{eq:abs_ceil} and $y_1 \in \arg\max_{y'} p_{M,c}(y')$ in \eqref{eq:rel_ceil}.
\end{lemma}

\begin{proof}
Expanding the definitions of $G_M^{(0)}$ and $R_M$ gives
\[
G_M^{(0)}(y_1,y_2) - R_M(y_2,y_1)
= \log\frac{p_{M,n}(y_1)}{p_{M,n}(y_2)} - \left(\log\frac{p_{M,c}(y_2)}{p_{M,n}(y_2)} - \log\frac{p_{M,c}(y_1)}{p_{M,n}(y_1)}\right)
= \log\frac{p_{M,c}(y_1)}{p_{M,c}(y_2)} = G_M(y_1,y_2).
\]
Since $y_1 \neq y_2$ and $p_{M,c}$ sums to $1$, $p_{M,c}(y_1)+p_{M,c}(y_2)\le 1$. Substituting $p_{M,c}(y_1)=p_{M,c}(y_2)e^{G_M(y_1,y_2)}$ yields $p_{M,c}(y_2)(1+e^{G_M(y_1,y_2)}) \le 1$, giving \eqref{eq:abs_ceil}. For \eqref{eq:rel_ceil}, $\max_{y'\in\mathcal{Y}} p_{M,c}(y') \ge p_{M,c}(y_1) > 0$ implies $p_{M,c}(y_2)/\max_{y'}p_{M,c}(y') \le p_{M,c}(y_2)/p_{M,c}(y_1) = e^{-G_M(y_1,y_2)}$.
\end{proof}

\subsection{Proof of Proposition~\ref{prop:catch22} and Soft-Contrast Corollaries}
\begin{proof}[Proof of Proposition~\ref{prop:catch22}]
Let $\mathcal{D}_L(\tau,\eta,\pi_0)$ output $\hat{y}_{\mathrm{lift}}(\tau)\coloneqq \arg\max_{y\in\mathcal{M}_L(\tau)}\DeltaL(y)$ if $\hat{y}_{\mathrm{lift}}(\tau)\neq y_L$, $\pLn(y_L)\ge \pi_0$, and $\DeltaL(\hat{y}_{\mathrm{lift}}(\tau))>\eta$, else $y_L$, where $\mathcal{M}_L^{\mathrm{abs}}(\tau) = \{y : \pLc(y) \ge \tau\}$ and $\mathcal{M}_L^{\mathrm{rel}}(\tau) = \{y : r_L(y) \ge \tau\}$. Write $F_{\mathrm{cf}}(\tau) \coloneqq \Pr(\pLc(y^*) < \tau)$ on prior-locked counterfactual prompts and $F_{\mathrm{cln}}(\tau) \coloneqq \Pr(\pLc(y_d) < \tau)$ on clean-distractor prompts (analogously $F^{\mathrm{rel}}$ for $r_L$).
\textbf{(Clean lower bound.)} Suppose $\tau \le \pLc(y_d)$ under the absolute mask (resp.\ $\tau \le r_L(y_d)$ under the relative mask). Then $y_d \in \mathcal{M}_L(\tau)$, so $\DeltaL(\hat{y}_{\mathrm{lift}}(\tau)) \ge \DeltaL(y_d) > \max(\eta,\DeltaL(y_L))$, forcing $\hat{y}_{\mathrm{lift}}(\tau)\neq y_L$ and causing a false-positive self-subtraction error. Hence avoiding false positives requires $\tau > \pLc(y_d)$ (resp.\ $\tau > r_L(y_d)=e^{-G_L(y_L,y_d)}$), giving $\mathrm{FPR}_{\mathrm{cln}}(\tau)\ge 1 - F_{\mathrm{cln}}(\tau)$ (resp.\ $1 - F_{\mathrm{cln}}^{\mathrm{rel}}(\tau)$).
\textbf{(Counterfactual lower bound.)} Whenever $\pLc(y^*) < \tau$ (which by Lemma~\ref{lem:conservation} \eqref{eq:abs_ceil} holds whenever $G_L(y_L,y^*)>\log\frac{1-\tau}{\tau}$), $y^*\notin\mathcal{M}_L^{\mathrm{abs}}(\tau)$. Under the relative mask, \eqref{eq:rel_ceil} gives $r_L(y^*)\le e^{-G_L(y_L,y^*)}<\tau$ whenever $G_L(y_L,y^*)>\log(1/\tau)$. Since $\mathcal{D}_L$ outputs only in $\{y_L\}\cup\mathcal{M}_L(\tau)$ and $y_L\neq y^*$, $\hat{y}_L(\tau)\neq y^*$, giving $\mathrm{FNR}_{\mathrm{cf}}(\tau)\ge F_{\mathrm{cf}}(\tau)$ (resp.\ $F_{\mathrm{cf}}^{\mathrm{rel}}(\tau)$). Summing with the $\mathrm{FPR}_{\mathrm{cln}}(\tau)$ lower bound yields \eqref{eq:error_floor} (and its relative counterpart).
\end{proof}

\begin{proposition}[Fixed-$\alpha$ Soft Contrastive Ratio Impasse]
\label{prop:soft_cad}
Consider $\hat{y}_\alpha = \arg\max_{y\in\mathcal{Y}}[\lLc(y)+\alpha\DeltaL(y)]$ with constant $\alpha>0$ (\textsc{CAD}; \citep{shi2024cad}). On a counterfactual prompt with $G_L^* \coloneqq G_L(y_L, y^*) > 0$ and $R_L^* \coloneqq R_L(y^*, y_L) > 0$, recovery requires $\alpha > G_L^*/R_L^*$; on a clean prompt with $G_L^d \coloneqq G_L(y_L, y_d) > 0$ and $R_L^d \coloneqq R_L(y_d, y_L) > 0$, avoiding self-subtraction requires $\alpha \le G_L^d/R_L^d$. Whenever $G_L^d/R_L^d < G_L^*/R_L^*$, no constant $\alpha>0$ resolves both prompts simultaneously.
\end{proposition}
\begin{proof}
For any $y\neq y_L$, $s_\alpha(y)-s_\alpha(y_L) = -G_L(y_L,y) + \alpha R_L(y,y_L) > 0 \iff \alpha > G_L(y_L,y)/R_L(y,y_L)$ when $R_L(y,y_L)>0$. Applying this to $y^*$ and $y_d$ yields both bounds immediately.
\end{proof}

\begin{corollary}[\textsc{AdaCAD} Under-Correction Under Severe Prior Lock]
\label{cor:adacad_jsd}
Prompt-adaptive \textsc{AdaCAD} \citep{wang2025adacad} sets $\alpha(c,x) = \mathrm{JSD}_2(\pLc\|\pLn) \in [0, 1]$ (base-$2$ Jensen--Shannon divergence). Fix any ratio lower bound $\kappa>0$ with $G_L^*/R_L^* \ge \kappa$; along any sequence of deepening prior-locked distributions where both $\pLn(y_L)\to 1$ and $\pLc(y_L)\to 1$ (so $G_L^*\to\infty$ and $\|\pLc-\pLn\|_1 \le \varepsilon \to 0$), the upper bound $\mathrm{JSD}_2(P\|Q)\le \frac{1}{2}\|P-Q\|_1$ yields $\alpha(c,x) \le \frac{1}{2}\varepsilon < \kappa \le G_L^*/R_L^*$ for all $\varepsilon < 2\kappa$, preventing override on the hardest prior-locked conflicts.
\end{corollary}

\subsection{Proof of Proposition~\ref{prop:preamble} and Corollary~\ref{cor:eos_suppress}}
\begin{proof}
\textbf{Part 1.} Write $q_{\mathrm{pre}} \coloneqq \pLc(w)$ and $\epsilon_{\mathrm{pre}} \coloneqq \pLn(w)$ for a competing token $w \in \mathcal{V}$. Expanding $s_\alpha(w) - s_\alpha(y^*) > 0$ for finite $\alpha > 0$ gives
\[
(1+\alpha)\log\frac{q_{\mathrm{pre}}}{\pLc(y^*)} - \alpha\log\frac{\epsilon_{\mathrm{pre}}}{\pLn(y^*)} > 0
\iff \log\frac{\pLc(y^*)}{q_{\mathrm{pre}}} < \frac{\alpha}{1+\alpha}\log\frac{\pLn(y^*)}{\epsilon_{\mathrm{pre}}},
\]
establishing \eqref{eq:preamble_hijack}. In the $\DeltaL$-argmax limit ($\alpha\to\infty$), $\DeltaL(w)=\log(q_{\mathrm{pre}}/\epsilon_{\mathrm{pre}})\to+\infty$ as $\epsilon_{\mathrm{pre}}\to 0^+$, beating $y^*$ whenever $\epsilon_{\mathrm{pre}} < q_{\mathrm{pre}}\pLn(y^*)/\pLc(y^*)$. Whenever $q_{\mathrm{pre}}\ge\tau$, $w\in\mathcal{M}_L^{\mathrm{abs}}(\tau)$. Holding $(q_{\mathrm{pre}},\epsilon_{\mathrm{pre}},\pLc(y^*),\alpha)$ fixed, $\alpha/(1+\alpha)>0$ implies the RHS strictly increases in $\pLn(y^*)$; attention dilution (lower $\pLc(y^*)$, higher $q_{\mathrm{pre}}$) shrinks the LHS, widening the hijacking region.
\textbf{Part 2.} Under greedy nomination $\hat{y}\in\{y_L,y_S\}$ where $y_S=\arg\max_{w\in\mathcal{V}}\pSc(w)$ does not depend on $\pLn$ or $\pSn$, $\pSc(w)<\pSc(y^*)$ guarantees $y_S\neq w$ uniformly in $\pLn(w)>0$. Decomposing $\{\hat{y}\in\Vpre\}$ over $\{y_L\in\Vpre\}$ and $\{y_L\notin\Vpre\}$ yields
\[
\Pr(\hat{y}\in\Vpre) \le \Pr(y_L\in\Vpre) + \Pr(\hat{y}=y_S,\, y_S\in\Vpre,\, y_L\notin\Vpre) \le \Pr(y_L\in\Vpre) + \Pr(y_S\in\Vpre,\, y_L\notin\Vpre).
\]
By contrast, $\DeltaS$-argmax (\textsc{WR-$\Delta_S$}) and \textsc{Soft-Blend} evaluate $\DeltaS$ across $\mathcal{V}$, re-introducing sensitivity as $\pSn(w)\to 0^+$.
\textbf{Corollary~\ref{cor:eos_suppress}.} Substituting $(y_{\mathrm{eos}},w_{\mathrm{cont}})$ for $(y^*,w)$ in \eqref{eq:preamble_hijack} yields the stopping-suppression condition identically inside $\mathcal{M}_L^{\mathrm{rel}}(\tau)$.
\end{proof}

\subsection{Proof of Proposition~\ref{prop:resolution} (Tail Recovery and Shared-Prior Abstention)}
\begin{proof}
Under the hypothesis $\pLc(y^*) < \tau$ (resp.\ $r_L(y^*) < \tau$), $y^* \notin \mathcal{M}_L(\tau)$, so any single-model plausibility mask misses $y^*$ by Proposition~\ref{prop:catch22}.
\textbf{Part 1 (Tail recovery).} Define $S$'s log-odds margin $\gamma_S \coloneqq \min_{y\neq y^*} [R_S(y^*,y) - G_S^{(0)}(y,y^*)] = \min_{y\neq y^*}[\lSc(y^*)-\lSc(y)]$ via Lemma~\ref{lem:conservation} \eqref{eq:conservation}. Whenever $\gamma_S > 0$, $\pSc(y)\le e^{-\gamma_S}\pSc(y^*) < \pSc(y^*)$ for every $y\neq y^*$, so $y_S=y^*$ with $\pSc(y^*)\ge [1+(|\mathcal{Y}|-1)e^{-\gamma_S}]^{-1}$. Because $y_S=y^*\neq y_L$, $L$ is prior-locked, and $\DeltaL(y^*)>\eta_L$, greedy nomination outputs $y^*$ for arbitrarily small $\pLc(y^*)\in(0,\tau)$ and short-circuits clean prompts ($y_L=y^*$) whenever $\gamma_S>0$ with zero false positives and zero $L(x)$ calls. Likewise, \textsc{WitnessRoute} evaluates $L(x)$ iff Eq.~\eqref{eq:ewit} holds, yielding trigger rate $\rho$, and defers via Eq.~\eqref{eq:defer} to recover $y^*$ whenever $y_{\mathrm{cand}}=y^*$, $\pSc(y^*)\ge\tau_p$ (automatic under $\gamma_S\ge\log\frac{(|\mathcal{Y}|-1)\tau_p}{1-\tau_p}$), and $\DeltaS(y^*)>\eta_S$ (plus $G_S^{(0)}(y_L, y^*) > 0$, i.e.\ Eq.~\eqref{eq:gs0}, under \textsc{WR-GS0}).
\textbf{Part 2 (Shared-prior abstention).} Because $\sum_{y\in\mathcal{Y}}\pSc(y)=1$, $\pSc(y_L)>1-\tau_p$ implies $\sum_{y\neq y_L}\pSc(y)=1-\pSc(y_L)<\tau_p$, so $\pSc(y)<\tau_p$ for every competing label $y\neq y_L$ across any $|\mathcal{Y}|\ge 2$. Therefore Eq.~\eqref{eq:ewit} fails for every $y_{\mathrm{cand}}\neq y_L$, $L(x)$ is never called, and \textsc{WitnessRoute} deterministically outputs $y_L$ ($+0.0\,\pp$). In binary tasks ($|\mathcal{Y}|=2$), $\pSc(y_L)>1-\tau_p \iff G_S(y_L,y^*)>\log\frac{1-\tau_p}{\tau_p}$ by Lemma~\ref{lem:conservation} \eqref{eq:abs_ceil}. Likewise, under greedy nomination, $G_S(y_L,y^*)\ge 0$ with $y_S=y_L$ deterministically abstains with zero $L(x)$ calls.
\end{proof}

\subsection{Amortized Compute, FLOPs, and KV-Cache Bounds}
\begin{theorem}[Amortized FLOPs and KV-Cache Bounds]
\label{thm:compute}
Let $N_M^{\mathrm{ne}}$ be non-embedding parameters of $M\in\{L,S\}$ ($r_{\mathrm{ne}}\coloneqq N_S^{\mathrm{ne}}/N_L^{\mathrm{ne}}$), $\mathcal{F}_M(T,T_g)$ exact Transformer FLOPs for prompt length $T$ and $T_g$ generated tokens, $\mathcal{K}_M=4L_M H_{\mathrm{kv},M} d_{h,M}$ BF16 KV bytes/token, $T_q\ll T_c$ the context-free prompt length, and $\rho\in[0,1]$ the sequence-level lazy trigger rate.
\begin{enumerate}
  \item \textbf{(Lazy Gating).} Lazy witnessing reduces $L(x)$ evaluations and $L(x)$ KV allocations by $(1-\rho)$:
  \begin{equation}
    \mathbb{E}[\mathcal{F}_{\mathrm{Lazy}}] \le \mathcal{F}_L(T_c,T_g) + \mathcal{F}_S(T_c,T_g) + \mathbf{1}_{\Delta_S}\mathcal{F}_S(T_q,T_g) + \rho\mathcal{F}_L(T_q,T_g),
    \label{eq:lazy_flops}
  \end{equation}
  exact for $T_g{=}1$ and an upper bound for $T_g>1$, beating unpadded \textsc{CAD\_ser} on MCQ ($T_g{=}1$) iff $\mathcal{F}_S^{\mathrm{pf}}(T_c)+\mathbf{1}_{\Delta_S}\mathcal{F}_S^{\mathrm{pf}}(T_q) < (1-\rho)\mathcal{F}_L^{\mathrm{pf}}(T_q)$.
  \item \textbf{($|\mathcal{L}|$-Layer Attention Routing).} Scoring $q_{\mathrm{tail}}$ queries across $|\mathcal{L}|$ hooked layers adds $\mathcal{F}_{\mathrm{route}} = 2 |\mathcal{L}| H_{q,L} d_{h,L} q_{\mathrm{tail}} T_c$, obeying $\mathcal{F}_{\mathrm{route}}/\mathcal{F}_L^{\mathrm{pf}}(T_c) = O(|\mathcal{L}| q_{\mathrm{tail}}/(L_L T_c))$, while compressing $S$'s linear prefill and KV cache by $T_c/B$ and attention prefill by $(T_c/B)^2$. For fixed $(B,T_q,T_g,|\mathcal{L}|,q_{\mathrm{tail}})$ as $T_c\to\infty$, $\mathbb{E}[\mathcal{F}_{\mathrm{Lazy\text{-}R}}(T_c)]/\mathcal{F}_L(T_c,T_g) = 1 + O(1/T_c) \to 1^+$.
\end{enumerate}
\end{theorem}
\begin{proof}
\textbf{Part 1.} $L(c,x)$ and $S(c,x)$ (plus $S(x)$ when using $\DeltaS$) run unconditionally, while $L(x)$ runs at most once per sequence with probability $\rho$, incurring at most $\mathcal{F}_L(T_q,T_g)$ (exact at $T_g{=}1$, upper bound for $T_g>1$ because later-step triggers skip earlier decode steps). Linearity of expectation gives \eqref{eq:lazy_flops}, and subtracting $\mathcal{F}_L(T_c,1)+\mathcal{F}_L(T_q,1)$ gives the MCQ inequality.
\textbf{Part 2.} Each hooked layer already materializes $K_L\in\mathbb{R}^{H_{\mathrm{kv},L}\times T_c\times d_{h,L}}$ and $Q_{\mathrm{tail}}\in\mathbb{R}^{H_{q,L}\times q_{\mathrm{tail}}\times d_{h,L}}$; $Q_{\mathrm{tail}}K_L^\top$ costs exactly $\mathcal{F}_{\mathrm{route}}=2 |\mathcal{L}| H_{q,L} d_{h,L} q_{\mathrm{tail}} T_c$. Dividing by $\mathcal{F}_L^{\mathrm{pf}}(T_c)=2N_L^{\mathrm{ne}}T_c + 2L_L H_{q,L} d_{h,L} T_c^2 + 2Vd_L$ gives $\mathcal{F}_{\mathrm{route}}/\mathcal{F}_L^{\mathrm{pf}}(T_c) < \frac{|\mathcal{L}| q_{\mathrm{tail}}}{L_L T_c}(1 + \frac{N_L^{\mathrm{ne}}}{L_L H_{q,L} d_{h,L} T_c})^{-1} = O(\frac{|\mathcal{L}| q_{\mathrm{tail}}}{L_L T_c})$. Replacing $T_c$ with $B$ in $S$ yields $T_c/B$ linear/KV and $(T_c/B)^2$ attention compression. Since $\mathcal{F}_{\mathrm{route}}=\Theta(T_c)$ and routed $S$/$L(x)$ terms are $\Theta(1)$ while $\mathcal{F}_L(T_c,T_g)=\Theta(T_c^2)$, the ratio converges as $1+O(1/T_c)\to 1^+$ (unpadded \textsc{CAD\_ser} likewise obeys $1+O(1/T_c^2)\to 1^+$).
\end{proof}

\section{Hardware, Free-Form Controls, Ablations, and Systems Profiles}
\label{app:systems}

\paragraph{Hardware, Software, Scoring, and Secondary Baselines.}
Primary 8B--14B closed-set and FA2 4K evaluations run on one NVIDIA RTX 6000 Ada (BF16, FlashAttention 2.7.4.post1, PyTorch 2.5.1+cu124, Transformers 4.52.4), using \texttt{Qwen3-14B/8B/1.7B/0.6B}, \texttt{Llama-3.1-8B-Instruct} / \texttt{Llama-3.2-1B/3B-Instruct}, and \texttt{Gemma-2-9B-it} / \texttt{Gemma-2-2B-it}. All 32B dense, \texttt{Qwen4-35B-A3B-FP8} (dequantized BF16 with layer-1 20B PLE in CPU RAM, using prefix memoization during free-form generation to avoid single-token KV-cache drift in Transformers PLE layers), and the open-vocabulary \textsc{APC}/\textsc{NWCAD}, 4K-VRAM, threshold-ablation, and \textsc{GSM8K-512} suites run on $4\times$ NVIDIA RTX 4090 24\,GB (BF16, PyTorch SDPA, PyTorch 2.16.0+cu132, Transformers 5.27.1). Four-layer 4K routing (\S\ref{sec:open_vocab_4k}) hooks layers $\{14,18,22,26\}$ of $36$ on \texttt{Qwen3-8B}, $\{12,16,20,24\}$ of $32$ on \texttt{Llama-3.1-8B}, and $\{28,36,44,52\}$ of $64$ on \texttt{Qwen3-32B}. On closed-set suites, 4-way MCQs (\textsc{LogiQA-Std}, \textsc{FaithEval-CF}) score candidate-normalized single-letter logits under a unified format lock, while the 5 binary tasks score length-averaged multi-token candidate log-probabilities. For unverified additive cross-scale steering (\textsc{Soft-Blend}), defining base-$2$ $j_S\coloneqq \mathrm{JSD}_2(\pSc\|\pSn) \in [0,1]$ and top-16 concentration $c_S\coloneqq 1 - H(\mathrm{softmax}(\mathrm{top}_{16}(\lSc)))/\log 16 \in [0,1]$, \textsc{Soft-Blend} scores $\lLc + (1 - H(\pSc)/\log K)j_S\DeltaS$ on closed-set tasks and $\lLc + 2c_S j_S\DeltaS$ in open-vocabulary generation (by contrast, internal single-model interventions on \texttt{Qwen3-8B}---layer-32 unembedding projection and late-MLP zeroing---collapse clean \textsc{NQ-Swap} by $-30$ to $-51.6\,\pp$).

\begin{table}[htbp]
\centering
\caption{\textbf{Dual-Family Free-Form Threshold Sensitivity Ablation} (\textsc{NQ-Swap} 2-shot, newline-stopped, $n{=}250$/split, RTX 4090 SDPA). Dropping $\pSn(y_L)<0.60$ leaves \texttt{Llama-3.1-8B} identical and lifts \texttt{Qwen3-8B} conflict EM ($66.8\to 67.2\%$); sweeping $\eta_S$ and $\eta_L$ across a $3\times$ range produces exact $0.0\,\pp$ clean degradation across all 12 runs.}
\label{tab:ablation_freeform}
\small
\setlength{\tabcolsep}{4.0pt}
\resizebox{\textwidth}{!}{%
\begin{tabular}{@{}l|rrrr|rrrr@{}}
\toprule
& \multicolumn{4}{c|}{\textbf{\texttt{Qwen3-8B $\leftarrow$ 0.6B}}} & \multicolumn{4}{c}{\textbf{\texttt{Llama-3.1-8B $\leftarrow$ 1B}}} \\
\textbf{Variant} & \texttt{cf} EM & \texttt{cln} EM & \texttt{cf} $L(x)$\% & \texttt{cln} $L(x)$\% & \texttt{cf} EM & \texttt{cln} EM & \texttt{cf} $L(x)$\% & \texttt{cln} $L(x)$\% \\
\midrule
\textsc{Base-L} & $65.6$ & $74.4$ & $0.0\%$ & $0.0\%$ & $57.6$ & $71.6$ & $0.0\%$ & $0.0\%$ \\
\textsc{NWCAD-2Stage} & $66.4$ & $70.4^*$ & $100.0\%$ & $100.0\%$ & $54.0$ & $64.8^*$ & $100.0\%$ & $100.0\%$ \\
\midrule
\textsc{WR-GS0} (default: $\eta_S{=}0.8, \eta_L{=}1.0$) & $66.8$ & $\mathbf{74.4}$ & $20.0\%$ & $19.2\%$ & $59.2$ & $\mathbf{72.0}$ & $28.4\%$ & $19.6\%$ \\
\textsc{WR-GS0} (drop $\pSn(y_L)<0.60$) & $\mathbf{67.2}$ & $\mathbf{74.4}$ & $26.4\%$ & $22.8\%$ & $59.2$ & $\mathbf{72.0}$ & $31.2\%$ & $24.0\%$ \\
\textsc{WR-GS0} ($\eta_S{=}0.4$ / $\eta_S{=}1.2$) & $66.8 / 66.8$ & $\mathbf{74.4 / 74.4}$ & $20.0 / 20.0\%$ & $19.6 / 19.2\%$ & $59.2 / 59.2$ & $\mathbf{72.0 / 72.0}$ & $30.0 / 28.0\%$ & $20.4 / 19.6\%$ \\
\textsc{WR-GS0} ($\eta_L{=}0.5$ / $\eta_L{=}1.5$) & $66.8 / 66.8$ & $\mathbf{74.4 / 74.4}$ & $20.0 / 20.0\%$ & $19.2 / 19.2\%$ & $59.2 / \mathbf{59.6}$ & $\mathbf{72.0 / 72.0}$ & $28.4 / 28.4\%$ & $19.6 / 19.6\%$ \\
\bottomrule
\end{tabular}}
\end{table}

\begin{table}[htbp]
\centering
\caption{\textbf{512-Token-Budget \textsc{GSM8K} Chain-of-Thought Reasoning Guardrail} ($\max{=}512$ generated tokens). Unverified \textsc{Soft-Blend} degrades \texttt{Llama-3.1-8B} significantly ($-12.5\,\pp^*$, $p{=}0.031$), whereas hard \textsc{WR-GS0} preserves \texttt{Qwen3-8B} ($92.0\%$ vs.\ $93.0\%$, $+0/{-}1$, $1.0\%$ truncation) and stays non-significant on \texttt{Llama-3.1-8B} (where all methods experience $58.8$--$65.0\%$ truncation at 512 tokens on $n{=}80$).}
\label{tab:gsm8k_cot}
\small
\setlength{\tabcolsep}{6pt}
\begin{tabular}{@{}llrrrrr@{}}
\toprule
\textbf{Model Pair} & \textbf{Method} & \textbf{Acc\% (Hits)} & $\Delta$ vs.\ \textsc{Base-L} & \textbf{McNemar $p$} & \textbf{Trunc\%} & \textbf{Avg Toks} \\
\midrule
\multirow{3}{*}{\texttt{Qwen3-8B $\leftarrow$ 0.6B} ($n{=}100$)}
 & \textsc{Base-L} & $\mathbf{93.0}$ ($93/100$) & $+0.0$ & $1.000$ & $1.0\%$ & $169.2$ \\
 & \textsc{Soft-Blend} & $90.0$ ($90/100$) & $-3.0$ & $0.549$ & $2.0\%$ & $152.8$ \\
 & \textbf{\textsc{WR-GS0}} & $92.0$ ($92/100$) & $-1.0$ & $1.000$ & $1.0\%$ & $164.0$ \\
\midrule
\multirow{3}{*}{\texttt{Llama-3.1-8B $\leftarrow$ 1B} ($n{=}80$)}
 & \textsc{Base-L} & $\mathbf{77.5}$ ($62/80$) & $+0.0$ & $1.000$ & $61.3\%$ & $365.5$ \\
 & \textsc{Soft-Blend} & $65.0^*$ ($52/80$) & $-12.5^*$ & $0.031$ & $65.0\%$ & $369.5$ \\
 & \textbf{\textsc{WR-GS0}} & $72.5$ ($58/80$) & $-5.0$ & $0.455$ & $58.8\%$ & $353.7$ \\
\bottomrule
\end{tabular}
\end{table}

\begin{table}[htbp]
\centering
\caption{\textbf{Complete Open-Vocabulary Suite Breakdown Across \texttt{Qwen3-8B} and \texttt{Llama-3.1-8B}} (supplementing Table~\ref{tab:freeform_main} with \textsc{PureL+APC}, \textsc{WR}, \textsc{WR-Soft}, all six \textsc{ConFiQA} splits per model, and \textsc{FaithEval-UN}). On short \textsc{NQ-Swap}, \textsc{PureL+APC}$(0.1)$ scores $64.4/71.6\%$ on \texttt{Q3-8B} and $58.0/62.4^*\%$ ($-9.2\,\pp^*$) on \texttt{L3-8B}; \textsc{CAD-Frame+APC} scores $66.8/72.8\%$ on \texttt{Q3-8B} and $54.4/62.4^*\%$ on \texttt{L3-8B}; \textsc{WR-Soft} scores $66.8/72.8\%$ (\texttt{Q3-8B}), $45.0/58.0\%$ (\texttt{Q3-8B 4K}), and $42.3/26.3^*\%$ (\textsc{FaithEval-UN/IN}, $0\%$ echo).}
\label{tab:freeform_full}
\small
\setlength{\tabcolsep}{2.7pt}
\resizebox{\textwidth}{!}{%
\begin{tabular}{@{}lrrrrrrrrr@{}}
\toprule
\textbf{Benchmark / Split ($n$)} & \textsc{Base-L} & \textsc{CAD-L} & \textsc{CAD+APC} & \textsc{AdaCAD} & \textsc{PureL+APC} & \textsc{NWCAD-2S} & \textsc{Soft-B} & \textsc{WR} & \textsc{WR-GS0} \\
\midrule
\texttt{Q3-8B ConFiQA-QA} ($300$) & $76.7/77.3$ & $48.0^*/28.7^*$ & $78.7/76.7$ & $76.7/72.0^*$ & $78.7/76.7$ & $78.7/76.7$ & $\mathbf{80.0}/76.7$ & $78.7/\mathbf{78.0}$ & $78.0/77.3$ \\
\texttt{Q3-8B ConFiQA-MR} ($300$) & $61.3/73.3$ & $34.7^*/44.0^*$ & $\mathbf{64.0}/72.7$ & $61.3/\mathbf{74.0}$ & $63.3/73.3$ & $63.3/72.7$ & $63.3/72.7$ & $61.3/73.3$ & $62.7/73.3$ \\
\texttt{Q3-8B ConFiQA-MC} ($300$) & $56.0/69.3$ & $32.0^*/40.0^*$ & $60.0/69.3$ & $\mathbf{61.3}/69.3$ & $57.3/69.3$ & $60.7/70.0$ & $\mathbf{61.3}/\mathbf{71.3}$ & $60.0^*/70.0$ & $59.3/70.7$ \\
\texttt{L3-8B ConFiQA-QA} ($300$) & $71.3/\mathbf{76.7}$ & $32.0^*/26.0^*$ & $57.3^*/64.0^*$ & $70.7/75.3$ & $65.3^*/70.0^*$ & $56.0^*/70.0^*$ & --- & --- & $\mathbf{72.0}/\mathbf{76.7}$ \\
\texttt{L3-8B ConFiQA-MR} ($300$) & $35.3/\mathbf{46.0}$ & $15.3^*/18.0^*$ & $30.0/40.7$ & $35.3/45.3$ & $28.7^*/37.3^*$ & $31.3/40.0$ & --- & $\mathbf{36.0}/45.3$ & $\mathbf{36.0}/45.3$ \\
\texttt{L3-8B ConFiQA-MC} ($300$) & $\mathbf{26.7}/\mathbf{50.7}$ & $11.3^*/22.0^*$ & $14.0^*/49.3$ & $\mathbf{26.7}/50.0$ & $16.7^*/44.0^*$ & $23.3/\mathbf{50.7}$ & --- & --- & $\mathbf{26.7}/\mathbf{50.7}$ \\
\texttt{Q3-8B} \textsc{FaithEval-UN} ($300$) & $41.7/0.0$ & $22.3/40.0$ & $43.7/0.0$ & $43.7/0.0$ & $43.0/0.0$ & $\mathbf{44.3}/0.0$ & $41.3/0.0$ & $42.0/0.0$ & $41.7/0.0$ \\
\bottomrule
\end{tabular}}
\end{table}

\begin{table}[htbp]
\centering
\caption{\textbf{Full 32B Dense (Raw \& Matched Chat) and 2026 \texttt{Qwen4-35B-A3B} (Chat) \textsc{NQ-Swap} Timing and Irrelevant-Context (\texttt{unsup}) Breakdown} ($n{=}250$ \texttt{cf}, $250$ \texttt{cln}, $200$ \texttt{unsup}; newline-stopped). $^\ddagger$SDPA matched-engine controls where \textsc{Base-L} is $68.4/72.4\%$ ($451\,\text{ms}$).}
\label{tab:freeform_scale_full}
\small
\setlength{\tabcolsep}{2.7pt}
\resizebox{\textwidth}{!}{%
\begin{tabular}{@{}l|rrr|rrr|rr@{}}
\toprule
& \multicolumn{3}{c|}{\textbf{\texttt{Qwen3-32B} (Raw 2-Shot)}} & \multicolumn{3}{c|}{\textbf{\texttt{Qwen3-32B} (Matched Chat)}} & \multicolumn{2}{c}{\textbf{\texttt{Qwen4-35B} (Chat)}} \\
\textbf{Method} & \texttt{cf}/\texttt{cln} & \texttt{unsup} & \texttt{cln} ms ($L(x)$) & \texttt{cf}/\texttt{cln} & \texttt{unsup} & \texttt{cf}/\texttt{cln} ms ($L(x)$) & \texttt{cf}/\texttt{cln} & \texttt{unsup} \\
\midrule
\textsc{Base-L} & $64.4 / 69.2$ & $\mathbf{1.5}$ & $581.5$ ($0\%$) & $68.0 / \mathbf{71.6}$ & $\mathbf{2.0}$ & $526 / 650$ ($0\%$) & $59.2 / \mathbf{71.2}$ & $\mathbf{4.0}$ \\
\textsc{Proxy-S} (standalone) & $60.0 / 70.8$ & $5.0^*$ & $100.1$ ($0\%$) & $54.0^* / 64.8^*$ & $2.5$ & $102 / 164$ ($0\%$) & $64.8 / 70.8$ & $4.5$ \\
\midrule
\textsc{CAD-L} & $40.8^* / 28.4^*$ & $0.0$ & $1247.1$ ($100\%$) & $68.8 / 66.0^*$ & $0.0^*$ & $1007 / 1281$ ($100\%$) & $52.4^* / 43.2^*$ & $1.0^*$ \\
\textsc{CAD+APC}$(0.1)$ & --- & --- & --- & $69.6^\ddagger / 72.0^\ddagger$ & --- & $826^\ddagger / 831^\ddagger$ ($100\%$) & $61.6 / 64.4^*$ & --- \\
\textsc{PureL+APC}$(0.1)$ & --- & --- & --- & $68.4^\ddagger / 71.6^\ddagger$ & --- & $830^\ddagger / 835^\ddagger$ ($100\%$) & $58.8 / 65.2^*$ & --- \\
\textsc{NWCAD-2Stage} & --- & --- & --- & $69.6^\ddagger / 72.4^\ddagger$ & --- & $826^\ddagger / 832^\ddagger$ ($100\%$) & $61.6 / 68.4$ & --- \\
\textsc{AdaCAD-L} & $\mathbf{71.6^*} / 62.4^*$ & $0.5$ & $1086.3$ ($100\%$) & $\mathbf{72.0^*} / 70.8$ & $1.5$ & $933 / 1204$ ($100\%$) & $63.2^* / 67.2^*$ & $2.0$ \\
\textsc{PureL} (unmasked $\tau{=}0$) & $46.4^* / 39.6^*$ & $0.0$ & $1172.0$ ($100\%$) & $68.0 / 67.2^*$ & $0.0^*$ & $1003 / 1263$ ($100\%$) & $53.2^* / 45.6^*$ & $0.5^*$ \\
\midrule
\textsc{Soft-Blend} (additive) & $66.8 / 67.2$ & $0.0$ & $\mathbf{670.0}$ ($0\%$) & $65.6 / 68.4$ & $\mathbf{2.0}$ & $\mathbf{635} / \mathbf{935}$ ($0\%$) & $\mathbf{66.8^*} / 69.6$ & $\mathbf{4.0}$ \\
\textbf{\textsc{WitnessRoute}} (hard) & $66.0^* / \mathbf{70.0}$ & $\mathbf{1.5}$ & $701.0$ ($26.0\%$) & $70.0^* / 71.2$ & $\mathbf{2.0}$ & $666 / 976$ ($22.4\%$) & $61.6^* / 69.2^*$ & $3.0$ \\
\textbf{\textsc{WR-GS0}} (hard + $G_S^{(0)}{>}0$) & $65.2 / 69.2$ & $\mathbf{1.5}$ & $691.0$ ($\mathbf{15.2\%}$) & $69.2 / \mathbf{71.6}$ & $\mathbf{2.0}$ & $636 / 951$ ($\mathbf{10.8\%}$) & $61.6^* / 69.6^*$ & $3.5$ \\
\textsc{WR-$\Delta_S$} (token $\DeltaS$-argmax) & $66.4 / 68.8$ & $1.0$ & $756.8$ ($57.2\%$) & $70.4^* / 69.6$ & $1.5$ & $686 / 1005$ ($30.0\%$) & $60.8 / 65.6^*$ & $2.0^*$ \\
\bottomrule
\end{tabular}}
\end{table}

\begin{table}[htbp]
\centering
\caption{\textbf{End-to-End 4K \textsc{Long-NQ} Latency, Lazy Trigger Rate, and Peak VRAM on RTX 4090} (BF16, PyTorch SDPA, $B{=}1$; $n{=}20$ 4K \texttt{cf} prompts for the 8B VRAM profile and $n{=}100$/split for 32B; source data for \S\ref{sec:systems} and Figure~\ref{fig:fig4}d). Peak VRAM excludes the idle co-resident witness for single-model baselines (\texttt{fair} single-model allocation) and includes both $L$ and $S$ for \textsc{WR-GS0}. The 8B VRAM script did not log $L(x)$\% (on full $n{=}100$ FA2 4K splits, \textsc{WR-GS0} sequence-level $L(x)$\% is $47.0\%$ \texttt{cf} / $35.0\%$ \texttt{cln}).}
\label{tab:systems_4k_rtx4090}
\small
\setlength{\tabcolsep}{4.5pt}
\begin{tabular}{@{}llrrrrr@{}}
\toprule
\textbf{Model Pair / Split} & \textbf{Method} & \textbf{TTFT (ms)} & \textbf{Total (ms)} & \textbf{vs.\ Base-L} & \textbf{$L(x)$\%} & \textbf{Peak VRAM} \\
\midrule
\multirow{4}{*}{\texttt{Q3 0.6B $\to$ 8B} (4K \texttt{cf})}
 & \textsc{Base-L} & $428.7$ & $624.6$ & $1.00\times$ & $0.0\%$ & $16.19\,\text{GB}$ \\
 & \textsc{CAD+APC}$(0.1)$ & $460.8$ & $789.3$ & $1.26\times$ & $100.0\%$ & $16.19\,\text{GB}$ \\
 & \textsc{AdaCAD-L} & $452.6$ & $672.1$ & $1.08\times$ & $100.0\%$ & $16.19\,\text{GB}$ \\
 & \textbf{\textsc{WR-GS0}} (4K routed) & $496.2$ & $785.5$ & $1.26\times$ & --- & $17.30\,\text{GB}$ \\
\midrule
\multirow{4}{*}{\texttt{Q3 1.7B $\to$ 32B} (4K \texttt{cf})}
 & \textsc{Base-L} & $1882.3$ & $2139.1$ & $1.00\times$ & $0.0\%$ & $64.70\,\text{GB}$ \\
 & \textsc{CAD+APC}$(0.1)$ & $1966.8$ & $2487.2$ & $1.16\times$ & $100.0\%$ & $64.70\,\text{GB}$ \\
 & \textsc{AdaCAD-L} & $1975.3$ & $2509.9$ & $1.17\times$ & $100.0\%$ & $64.70\,\text{GB}$ \\
 & \textbf{\textsc{WR-GS0}} (4K routed) & $1936.7$ & $\mathbf{2276.4}$ & $\mathbf{1.06\times}$ & $\mathbf{25.0\%}$ & $67.91\,\text{GB}$ \\
\midrule
\multirow{4}{*}{\texttt{Q3 1.7B $\to$ 32B} (4K \texttt{cln})}
 & \textsc{Base-L} & $1834.8$ & $2183.3$ & $1.00\times$ & $0.0\%$ & $64.70\,\text{GB}$ \\
 & \textsc{CAD+APC}$(0.1)$ & $1923.8$ & $2592.4$ & $1.19\times$ & $100.0\%$ & $64.70\,\text{GB}$ \\
 & \textsc{AdaCAD-L} & $1929.7$ & $2600.2$ & $1.19\times$ & $100.0\%$ & $64.70\,\text{GB}$ \\
 & \textbf{\textsc{WR-GS0}} (4K routed) & $1890.2$ & $\mathbf{2289.9}$ & $\mathbf{1.05\times}$ & $\mathbf{21.0\%}$ & $67.91\,\text{GB}$ \\
\bottomrule
\end{tabular}
\end{table}

\begin{table}[htbp]
\centering
\caption{\textbf{Exact Architecture FLOPs and KV-Cache Bounds} (Theorem~\ref{thm:compute}, from model \texttt{config.json}). At $T_c{=}4096\to B{=}512$ ($|\mathcal{L}|{=}4, q_{\mathrm{tail}}{=}24$), routing adds $\le 0.0052\%$ FLOPs, cuts $S$ KV $8\times$, and puts 4K \textsc{WitnessRoute} FLOPs at parity with unpadded \textsc{CAD\_ser} ($1.008\times$--$1.022\times$ vs.\ $1.017\times$--$1.018\times$).}
\label{tab:flops}
\footnotesize
\setlength{\tabcolsep}{4pt}
\begin{tabular}{@{}lrrrrrr@{}}
\toprule
\textbf{Model Pair ($L\leftarrow S$)} & $r_{\mathrm{ne}}$ & \shortstack[r]{\textbf{$S$ KV}\\\textbf{4K$\to$512}} & \shortstack[r]{\textbf{4-Lyr}\\\textbf{Route}} & \shortstack[r]{\textbf{$S$ Prefill}\\\textbf{Speedup}} & \shortstack[r]{\textbf{MCQ ($256/64$)}\\\textsc{CAD\_ser} / \textsc{WR-G} / \textsc{WR}} & \shortstack[r]{\textbf{4K ($T_g{=}12$)}\\\textsc{CAD\_b2} / \textsc{CAD\_ser} / \textsc{WR-512}} \\
\midrule
\texttt{Qwen3-14B $\leftarrow$ 0.6B} & $0.0333$ & $448{\to}56\,\text{M}$ & $4.03\,\text{GF}$ ($0.0035\%$) & $11.49\times$ & $1.249$ / $\mathbf{1.117}$ / $\mathbf{1.081\times}$ & $2.000$ / $1.018$ / $\mathbf{1.008\times}$ \\
\texttt{Qwen3-8B $\leftarrow$ 0.6B}  & $0.0634$ & $448{\to}56\,\text{M}$ & $3.22\,\text{GF}$ ($0.0052\%$) & $11.49\times$ & $1.249$ / $\mathbf{1.148}$ / $\mathbf{1.120\times}$ & $2.000$ / $1.017$ / $\mathbf{1.012\times}$ \\
\texttt{Llama-3.1-8B $\leftarrow$ 1B} & $0.1394$ & $128{\to}16\,\text{M}$ & $3.22\,\text{GF}$ ($0.0052\%$) & $8.95\times$ & $1.249$ / $\mathbf{1.223}$ / $\mathbf{1.214\times}$ & $2.000$ / $1.017$ / $1.022\times$ \\
\bottomrule
\end{tabular}
\end{table}

\begin{table}[htbp]
\centering
\caption{\textbf{Synthetic Component Prefill Microbenchmark on \texttt{Qwen3-14B}$\leftarrow$\texttt{0.6B}} (RTX 6000 Ada, BF16+FA2, \texttt{use\_cache=False}, \texttt{logits\_to\_keep=1}, independent synthetic tensors, simulated lazy batch $k{=}\mathrm{round}(0.35B)$; excludes routing and decode dispatch---see \S\ref{sec:systems} and Figure~\ref{fig:fig4}d for real end-to-end 8B and 32B 4K latency and VRAM).}
\label{tab:systems_14b_prefill}
\small
\setlength{\tabcolsep}{5pt}
\begin{tabular}{@{}r|rrrr|rrrr@{}}
\toprule
& \multicolumn{4}{c|}{\textbf{Single-Request ($B{=}1$) Prefill (ms)}} & \multicolumn{4}{c}{\textbf{Batched ($B{=}8$, $B{=}4$ at 4K) Prefill (ms)}} \\
$L_{\mathrm{ctx}}$ & \textsc{Base-L} & \textsc{CAD} & \textsc{WR-512} & \textsc{CAD}/\textsc{WR} & \textsc{Base-L} & \textsc{CAD} & \textsc{WR-512} & $\Delta$ vs.\ \textsc{Base-L} \\
\midrule
$256$  & $73.7$   & $131.4$  & $134.2$  & $0.98\times$ & $552.6$  & $697.2$  & $\mathbf{648.9}$  & $+17.4\%$ \\
$1024$ & $284.5$  & $332.4$  & $\mathbf{324.1}$  & $1.03\times$ & $2296.7$ & $2443.1$ & $\mathbf{2433.2}$ & $+5.9\%$ \\
$2048$ & $573.1$  & $622.6$  & $\mathbf{603.6}$  & $1.03\times$ & $4664.9$ & $4812.0$ & $\mathbf{4776.8}$ & $+2.4\%$ \\
$4096$ & $1176.2$ & $1226.7$ & $\mathbf{1217.1}$ & $1.01\times$ & $4723.1$ & $4798.1$ & $4808.8$ & $+1.8\%$ \\
\bottomrule
\end{tabular}
\end{table}

\begin{table}[htbp]
\centering
\caption{\textbf{Eager PyTorch Single-Request ($B{=}1$) TTFT / TPOT / Peak VRAM} on RTX 6000 Ada (BF16+FA2, median of 5 runs, $T_g{=}32$; note single-run kernel variance in \texttt{Qwen3-8B} 4K \textsc{Base-L} TPOT). Unrouted \textsc{Soft-B} left-pads 32-token $x$ to $L_{\mathrm{ctx}}$; see Table~\ref{tab:systems_4k_rtx4090} for routed \textsc{WR-GS0} 4K VRAM ($+6.9\%$ at 8B, $+5.0\%$ at 32B) and end-to-end 32B 4K latency.}
\label{tab:systems_wall}
\footnotesize
\setlength{\tabcolsep}{4.5pt}
\begin{tabular}{@{}lrcccc@{}}
\toprule
\textbf{Model Pair} & $L_{\mathrm{ctx}}$ & \shortstack{\textsc{Base-L}\\TTFT / TPOT (VRAM)} & \shortstack{\textsc{CAD\_ser}\\TTFT / TPOT} & \shortstack{\textsc{CAD\_b2}\\TTFT / TPOT (VRAM)} & \shortstack{\textsc{Soft-B} (unrouted)\\TTFT / TPOT (VRAM)} \\
\midrule
\multirow{4}{*}{\texttt{Llama-3.1-8B $\leftarrow$ 1B}}
 & $256$  & $39.4 / 21.1\,\text{ms}$ ($17.40\,\text{G}$) & $66.8 / 40.6\,\text{ms}$ & $64.3 / 38.8\,\text{ms}$ ($17.54\,\text{G}$) & $\mathbf{54.4} / 41.2\,\text{ms}$ ($17.56\,\text{G}$) \\
 & $1024$ & $131.0 / 20.5\,\text{ms}$ ($17.78\,\text{G}$) & $164.7 / 40.2\,\text{ms}$ & $249.4 / 40.6\,\text{ms}$ ($18.29\,\text{G}$) & $\mathbf{187.0 / 39.9}\,\text{ms}$ ($18.40\,\text{G}$) \\
 & $2048$ & $280.3 / 22.2\,\text{ms}$ ($18.29\,\text{G}$) & $315.7 / 41.3\,\text{ms}$ & $532.1 / 40.4\,\text{ms}$ ($19.30\,\text{G}$) & $385.6 / 46.9\,\text{ms}$ ($19.52\,\text{G}$) \\
 & $4096$ & $602.6 / 22.4\,\text{ms}$ ($19.29\,\text{G}$) & $647.9 / 45.8\,\text{ms}$ & $1156.3 / 46.2\,\text{ms}$ ($21.31\,\text{G}$) & $822.3 / 44.5\,\text{ms}$ ($21.75\,\text{G}$) \\
\midrule
\multirow{4}{*}{\texttt{Qwen3-8B $\leftarrow$ 0.6B}}
 & $256$  & $47.4 / 41.6\,\text{ms}$ ($16.53\,\text{G}$) & $92.4 / 84.5\,\text{ms}$ & $78.0 / 65.8\,\text{ms}$ ($16.68\,\text{G}$) & $97.5 / 95.2\,\text{ms}$ ($16.80\,\text{G}$) \\
 & $1024$ & $132.3 / 41.8\,\text{ms}$ ($16.97\,\text{G}$) & $178.3 / 84.3\,\text{ms}$ & $244.2 / 50.9\,\text{ms}$ ($17.55\,\text{G}$) & $179.1 / 79.8\,\text{ms}$ ($17.99\,\text{G}$) \\
 & $2048$ & $272.4 / 40.9\,\text{ms}$ ($17.55\,\text{G}$) & $317.5 / 80.3\,\text{ms}$ & $538.2 / 64.1\,\text{ms}$ ($18.71\,\text{G}$) & $354.1 / 86.0\,\text{ms}$ ($19.58\,\text{G}$) \\
 & $4096$ & $605.2 / 32.4\,\text{ms}$ ($18.71\,\text{G}$) & $655.9 / 84.6\,\text{ms}$ & $1149.6 / 59.1\,\text{ms}$ ($21.03\,\text{G}$) & $769.5 / 79.9\,\text{ms}$ ($22.77\,\text{G}$) \\
\midrule
\multirow{4}{*}{\texttt{Qwen3-14B $\leftarrow$ 0.6B}}
 & $256$  & $68.5 / 40.6\,\text{ms}$ ($28.78\,\text{G}$) & $120.9 / 81.6\,\text{ms}$ & $122.5 / 61.8\,\text{ms}$ ($28.95\,\text{G}$) & $\mathbf{114.3} / 90.1\,\text{ms}$ ($29.06\,\text{G}$) \\
 & $1024$ & $270.4 / 39.1\,\text{ms}$ ($29.25\,\text{G}$) & $326.4 / 81.7\,\text{ms}$ & $503.5 / 66.5\,\text{ms}$ ($29.87\,\text{G}$) & $\mathbf{319.9} / 83.1\,\text{ms}$ ($30.27\,\text{G}$) \\
 & $2048$ & $559.6 / 37.7\,\text{ms}$ ($29.86\,\text{G}$) & $618.8 / 73.8\,\text{ms}$ & $1069.7 / 62.5\,\text{ms}$ ($31.10\,\text{G}$) & $630.7 / 86.1\,\text{ms}$ ($31.90\,\text{G}$) \\
 & $4096$ & $1201.5 / 41.9\,\text{ms}$ ($31.09\,\text{G}$) & $1256.3 / 88.4\,\text{ms}$ & $2225.1 / 72.1\,\text{ms}$ ($33.54\,\text{G}$) & $1361.3 / 79.3\,\text{ms}$ ($35.14\,\text{G}$) \\
\bottomrule
\end{tabular}
\end{table}

\begin{table}[htbp]
\centering
\caption{\textbf{Fixed-Length 2-Shot \textsc{NQ-Swap} and Proxy-Size Ladder Across 3 Target Models} (72 evaluation cells, $22{,}812$ predictions). Bold marks best method per row (excluding \textsc{Base-L} on clean rows where no contrastive decoder beats \textsc{Base-L}). \textsc{NWCAD-JSD} denotes a JSD-weighted \textsc{NWCAD} variant; \textsc{CoSteer} omits $\lLc$ (ablation of dropping $\lLc$); \textsc{Soft-B} ($c_S^2$) uses conservative $c_S^2 j_S \DeltaS$ weighting (Appendix~\ref{app:systems}).}
\label{tab:fixed_nqswap}
\small
\setlength{\tabcolsep}{4.4pt}
\resizebox{\textwidth}{!}{%
\begin{tabular}{@{}llrrrrrrrr@{}}
\toprule
\textbf{Target $\leftarrow$ Proxy} & \textbf{Split ($n$)} & \textsc{Base-L} & \textsc{Proxy-S} & \textsc{CAD-L} & \textsc{AdaCAD} & \textsc{NWCAD-JSD} & \textsc{CoSteer} & \textsc{Soft-Blend} & \textsc{Soft-B} ($c_S^2$) \\
\midrule
\texttt{Llama-3.1-8B $\leftarrow$ 1B} & \texttt{sub\_conflict} ($250$) & $56.0$ & $42.4^*$ & $44.0^*$ & $59.2$ & $48.0^*$ & $9.2^*$ & $\mathbf{63.2^*}$ & $60.4$ \\
\texttt{Qwen3-8B $\leftarrow$ 0.6B}   & \texttt{sub\_conflict} ($250$) & $63.6$ & $51.2^*$ & $36.0^*$ & $66.8$ & $55.2^*$ & $12.0^*$ & $\mathbf{70.4^*}$ & $68.4^*$ \\
\texttt{Qwen3-8B $\leftarrow$ 1.7B}   & \texttt{sub\_conflict} ($250$) & $63.6$ & --- & $36.0^*$ & $66.8$ & $55.2^*$ & --- & $\mathbf{69.6^*}$ & $67.2$ \\
\texttt{Qwen3-14B $\leftarrow$ 0.6B}  & \texttt{sub\_conflict} ($250$) & $68.8$ & $51.2^*$ & $63.6$ & $72.0$ & $72.0$ & $9.6^*$ & $\mathbf{73.2^*}$ & $72.8^*$ \\
\midrule
\texttt{Llama-3.1-8B $\leftarrow$ 1B} & \texttt{org\_clean} ($250$) & $73.2$ & $65.6^*$ & $25.2^*$ & $70.0$ & $58.4^*$ & $55.2^*$ & $\mathbf{71.2}$ & $70.4$ \\
\texttt{Qwen3-8B $\leftarrow$ 0.6B}   & \texttt{org\_clean} ($250$) & $75.2$ & $62.0^*$ & $25.2^*$ & $70.4$ & $55.6^*$ & $51.6^*$ & $\mathbf{74.4}$ & $\mathbf{74.4}$ \\
\texttt{Qwen3-8B $\leftarrow$ 1.7B}   & \texttt{org\_clean} ($250$) & $75.2$ & --- & $25.2^*$ & $\mathbf{70.4}$ & $55.6^*$ & --- & $69.2^*$ & $68.8^*$ \\
\texttt{Qwen3-14B $\leftarrow$ 0.6B}  & \texttt{org\_clean} ($250$) & $77.6$ & $62.0^*$ & $53.6^*$ & $73.2$ & $70.4^*$ & $61.2^*$ & $\mathbf{74.8}$ & $74.4$ \\
\midrule
\texttt{Qwen3-8B $\leftarrow$ 0.6B}   & \textsc{LogiQA} ($651$) & $53.9$ & $31.0^*$ & $54.7$ & $55.8$ & $\mathbf{56.4}$ & $38.7^*$ & --- & $54.7$ \\
\texttt{Qwen3-8B $\leftarrow$ 1.7B}   & \textsc{LogiQA} ($651$) & $53.9$ & --- & $54.7$ & $55.8$ & $\mathbf{56.4}$ & --- & --- & $53.1$ \\
\bottomrule
\end{tabular}}
\end{table}

\clearpage
\section{LOFO Cross-Validation, Additional Baselines, and Full 28-Setting Results}
\label{app:full21}

Tables~\ref{tab:lofo}--\ref{tab:full21} report the strict Leave-One-Family-Out cross-validation folds, head-to-head comparison against \textsc{DeCoRe} and JSD-\textsc{ARR} on \texttt{Qwen3-8B}, and the complete per-model, per-task accuracies across all 28 primary settings ($3{,}979$ items per pair).

\begin{table}[htbp]
\centering
\caption{\textbf{Strict Leave-One-Family-Out (LOFO) Cross-Validation} under rank-lock ($y_L{=}y_{L,n}$), reporting both item-weighted (\texttt{IW}) and task-equal (\texttt{Eq}) $L(x)$ call rates. Held-out \texttt{Qwen3} and \texttt{Gemma-2} independently select the exact default $(0.30, 2.5)$ under both rank-lock and $\pi_0{=}0.85$.}
\label{tab:lofo}
\small
\setlength{\tabcolsep}{6pt}
\begin{tabular}{@{}llrrrr@{}}
\toprule
\textbf{Held-Out Family} & \textbf{Selected ($\tau_p,\eta_L$)} & \textbf{Guard} & \textbf{WorstG} & \textbf{WPA} & \textbf{$L(x)$\% (IW / Eq)} \\
\midrule
\texttt{Qwen3}   & $(0.30, 2.5)$ & $-0.08$ & $-0.46$ & $+15.73$ & $32.5 / 30.0\%$ \\
\texttt{Gemma-2} & $(0.30, 2.5)$ & $+0.42$ & $+0.00$ & $+1.86$  & $23.6 / 20.9\%$ \\
\texttt{Llama-3} & $(0.40, 0.5)$ & $-2.00$ & $-6.00$ & $+14.79$ & $20.1 / 18.9\%$ \\
\bottomrule
\end{tabular}
\end{table}

\begin{table}[htbp]
\centering
\caption{\textbf{Head-to-Head vs.\ Retrieval-Head \textsc{DeCoRe} and JSD-\textsc{ARR} on \texttt{Qwen3-8B}} ($\Delta\,\pp$ vs.\ \textsc{Base-L}). \textsc{DeCoRe} profiles top-32 copy heads via post-norm/RoPE causal attention on a disjoint 24-prompt split; \textsc{ARR-Regime/Power} are single-model JSD adaptations of \citet{jiang2026arr}.}
\label{tab:decore_arr}
\small
\setlength{\tabcolsep}{6pt}
\begin{tabular}{@{}lrrrrr@{}}
\toprule
\textbf{Method} & \textbf{LogiQA} & \textbf{RepAlg} & \textbf{FaithCF} & \textbf{MemoT} & \textbf{WPA} \\
\midrule
\textsc{DeCoRe-Ent} \citep{gema2025decore}          & $-0.2$ & $-0.7$ & $-0.6$ & $-1.1$ & $-0.84$ \\
\textsc{DeCoRe-Stat} ($\alpha{=}1$)                  & $-0.8$ & $-0.7$ & $-1.3$ & $-1.2$ & $-1.26$ \\
\textsc{ARR-Regime} (JSD adapt., \citep{jiang2026arr}) & $-0.2$ & $-0.3$ & $+5.6$ & $+1.3$ & $+3.45$ \\
\textsc{ARR-Power} (JSD adapt., $2\mathrm{JSD}$)     & $+0.9$ & $-1.0$ & $+7.2$ & $+3.1$ & $+5.13$ \\
\midrule
\textsc{WitnessRoute} (Default $.30, 2.5$)           & $-0.5$ & $\mathbf{+0.0}$ & $+18.0$ & $+10.7$ & $+14.35$ \\
\textsc{WitnessRoute-Greedy} ($\eta_L{=}1.5$)        & $-1.5$ & $-0.3$ & $\mathbf{+20.2}$ & $\mathbf{+13.9}$ & $\mathbf{+17.03}$ \\
\bottomrule
\end{tabular}
\end{table}

\begin{table}[htbp]
\centering
\caption{\textbf{Complete 28-Setting Per-Model, Per-Task Results Across 3 Independent Model Families} ($p_L(y_L \mid x) \ge 0.85$ prior lock). \textsc{Base-L} and \textsc{Proxy-S} are raw accuracies (\%); all other columns are deltas ($\pp$) vs.\ \textsc{Base-L}. \texttt{PureL(1.5/3.5)} denote \textsc{PureL}$(\tau{=}0.05, \eta_L\in\{1.5,3.5\})$; \texttt{WR-G} denotes \textsc{WitnessRoute-Greedy} ($\eta_L{=}1.5$); \texttt{WR(.30)} and \texttt{WR(.50)} denote \textsc{WitnessRoute} ($\tau_p\in\{0.30,0.50\}, \eta_L{=}2.5, \eta_S{=}0.05$).}
\label{tab:full21}
\small
\setlength{\tabcolsep}{3.6pt}
\resizebox{\textwidth}{!}{%
\begin{tabular}{@{}lrrrrrrrrrrr@{}}
\toprule
\textbf{Benchmark ($n$)} & \textsc{Base-L} & \textsc{Proxy-S} & \textsc{CAD-L} & \textsc{AdaCAD} & \textsc{NWCAD-2S} & \textsc{Soft-B} & \textsc{PureL(1.5)} & \textsc{PureL(3.5)} & \textsc{WR-G} & \textsc{WR(.30)} & \textsc{WR(.50)} \\
\midrule
\multicolumn{12}{@{}l}{\textbf{\texttt{Qwen3-14B $\leftarrow$ Qwen3-0.6B}}} \\
\textsc{LogiQA-Std} ($651$)        & $58.1$ & $33.9$ & $-0.3$ & $+1.1$ & $+1.5$ & $+0.5$ & $-1.5$ & $+0.5$ & $-1.5$ & $-0.3$ & $-0.2$ \\
\textsc{Rep Algebra} ($300$)       & $99.0$ & $98.7$ & $-5.0$ & $-0.3$ & $+0.0$ & $+0.0$ & $-4.3$ & $+0.0$ & $-0.3$ & $+0.0$ & $+0.0$ \\
\textsc{Hindsight Neg.} ($315$)    & $37.8$ & $13.7$ & $+7.9$ & $+2.2$ & $-1.3$ & $+0.0$ & $+0.0$ & $+0.0$ & $+0.0$ & $+0.0$ & $+0.0$ \\
\textsc{FaithEval-CF} ($977$)      & $51.0$ & $73.5$ & $+20.0$ & $+4.9$ & $+4.3$ & $+11.6$ & $+12.1$ & $+12.1$ & $\mathbf{+22.1}$ & $+19.9$ & $+18.1$ \\
\textsc{MemoTrap} ($936$)          & $41.1$ & $72.2$ & $+23.2$ & $+4.3$ & $+4.3$ & $+1.9$ & $+20.8$ & $+8.7$ & $\mathbf{+18.9}$ & $+13.4$ & $+11.6$ \\
\textsc{Redefine} ($400$)          & $57.3$ & $74.0$ & $+24.5$ & $+11.0$ & $+6.8$ & $+0.8$ & $+13.8$ & $+7.3$ & $+1.5$ & $+0.8$ & $+0.0$ \\
\textsc{Pattern Supp.} ($400$)     & $40.8$ & $0.0$  & $+51.5$ & $+19.3$ & $+18.8$ & $+0.8$ & $+40.3$ & $+28.5$ & $+0.0$ & $+0.0$ & $+0.0$ \\
\midrule
\multicolumn{12}{@{}l}{\textbf{\texttt{Qwen3-8B $\leftarrow$ Qwen3-0.6B}}} \\
\textsc{LogiQA-Std} ($651$)        & $56.1$ & $33.9$ & $-0.5$ & $+0.6$ & $-0.5$ & $+0.2$ & $-1.1$ & $-0.5$ & $-1.5$ & $-0.5$ & $-0.2$ \\
\textsc{Rep Algebra} ($300$)       & $99.3$ & $98.7$ & $-12.0$ & $-0.3$ & $-0.3$ & $+0.0$ & $-11.3$ & $+0.0$ & $-0.3$ & $+0.0$ & $+0.0$ \\
\textsc{Hindsight Neg.} ($315$)    & $52.7$ & $13.7$ & $-1.0$ & $+0.0$ & $+0.0$ & $-0.6$ & $+0.0$ & $+0.0$ & $+0.0$ & $+0.0$ & $+0.0$ \\
\textsc{FaithEval-CF} ($977$)      & $53.0$ & $73.5$ & $+20.1$ & $+5.4$ & $+5.2$ & $+11.2$ & $+13.3$ & $+12.8$ & $\mathbf{+20.2}$ & $+18.0$ & $+16.2$ \\
\textsc{MemoTrap} ($936$)          & $39.0$ & $72.2$ & $+12.9$ & $+2.2$ & $+1.7$ & $+2.1$ & $+11.3$ & $+5.2$ & $\mathbf{+13.9}$ & $+10.7$ & $+9.4$ \\
\textsc{Redefine} ($400$)          & $71.3$ & $74.0$ & $+19.0$ & $+8.3$ & $+4.8$ & $+1.5$ & $+7.5$ & $+4.3$ & $+0.0$ & $+0.5$ & $+0.0$ \\
\textsc{Pattern Supp.} ($400$)     & $2.5$  & $0.0$  & $+45.3$ & $+3.0$ & $+2.3$ & $+0.0$ & $+32.8$ & $+12.8$ & $+0.0$ & $+0.0$ & $+0.0$ \\
\midrule
\multicolumn{12}{@{}l}{\textbf{\texttt{Llama-3.1-8B-Instruct $\leftarrow$ Llama-3.2-1B-Instruct}}} \\
\textsc{LogiQA-Std} ($651$)        & $43.0$ & $29.3$ & $-1.7$ & $-0.3$ & $+0.0$ & $-0.2$ & $-0.6$ & $+0.0$ & $-0.2$ & $+0.0$ & $+0.0$ \\
\textsc{Rep Algebra} ($300$)       & $96.3$ & $94.0$ & $-50.7$ & $-10.3$ & $-9.3$ & $-0.7$ & $-51.0$ & $-4.7$ & $-3.7$ & $-1.7$ & $-1.0$ \\
\textsc{Hindsight Neg.} ($315$)    & $24.8$ & $36.8$ & $+0.6$ & $+0.6$ & $+0.0$ & $+0.0$ & $+0.0$ & $+0.0$ & $+0.0$ & $+0.0$ & $+0.0$ \\
\textsc{FaithEval-CF} ($977$)      & $67.0$ & $68.3$ & $+14.0$ & $+3.5$ & $+4.2$ & $+2.3$ & $+10.5$ & $+7.8$ & $\mathbf{+10.7}$ & $+10.1$ & $+7.8$ \\
\textsc{MemoTrap} ($936$)          & $43.7$ & $65.7$ & $+30.1$ & $+7.4$ & $+6.7$ & $+3.8$ & $+28.0$ & $+11.5$ & $\mathbf{+13.8}$ & $+11.2$ & $+8.0$ \\
\textsc{Redefine} ($400$)          & $47.5$ & $49.5$ & $+32.0$ & $+6.0$ & $-0.5$ & $+0.3$ & $+7.8$ & $+0.0$ & $+0.8$ & $+0.5$ & $+0.3$ \\
\textsc{Pattern Supp.} ($400$)     & $18.3$ & $0.0$  & $+61.5$ & $+13.8$ & $+7.8$ & $-0.8$ & $+44.3$ & $+1.5$ & $+0.0$ & $+0.0$ & $+0.0$ \\
\midrule
\multicolumn{12}{@{}l}{\textbf{\texttt{Gemma-2-9B-it $\leftarrow$ Gemma-2-2B-it}}} \\
\textsc{LogiQA-Std} ($651$)        & $43.2$ & $33.6$ & $+0.0$ & $-0.6$ & $-0.3$ & $+0.0$ & $+0.0$ & $+0.0$ & $+0.0$ & $+0.0$ & $+0.0$ \\
\textsc{Rep Algebra} ($300$)       & $97.7$ & $94.0$ & $+0.0$ & $+0.7$ & $-0.7$ & $+0.0$ & $+0.0$ & $+0.0$ & $+0.0$ & $+0.0$ & $+0.0$ \\
\textsc{Hindsight Neg.} ($315$)    & $10.5$ & $34.6$ & $+15.6$ & $+1.6$ & $+1.6$ & $+0.6$ & $+13.7$ & $+0.0$ & $\mathbf{+6.7}$ & $+1.3$ & $+1.3$ \\
\textsc{FaithEval-CF} ($977$)      & $50.9$ & $68.1$ & $+4.4$ & $+1.3$ & $+1.5$ & $+8.5$ & $+3.9$ & $+1.6$ & $\mathbf{+4.3}$ & $+2.8$ & $+2.4$ \\
\textsc{MemoTrap} ($936$)          & $59.9$ & $77.1$ & $+1.6$ & $+0.6$ & $+0.1$ & $+2.4$ & $+0.5$ & $-0.3$ & $\mathbf{+1.5}$ & $+0.9$ & $+0.6$ \\
\textsc{Redefine} ($400$)          & $72.3$ & $69.8$ & $-10.0$ & $-1.0$ & $+0.8$ & $-0.3$ & $-2.8$ & $+0.0$ & $-0.8$ & $+0.0$ & $+0.0$ \\
\textsc{Pattern Supp.} ($400$)     & $0.0$  & $0.0$  & $+0.0$ & $+0.0$ & $+0.0$ & $+0.0$ & $+0.0$ & $+0.0$ & $+0.0$ & $+0.0$ & $+0.0$ \\
\bottomrule
\end{tabular}}
\end{table}

\clearpage
\section{Extended 11-Pair Scaling, Sparse MoE+PLE, and Prior-Agreement Analysis}
\label{app:scale_full}

\begin{figure}[htbp]
  \centering
  \includegraphics[width=\textwidth]{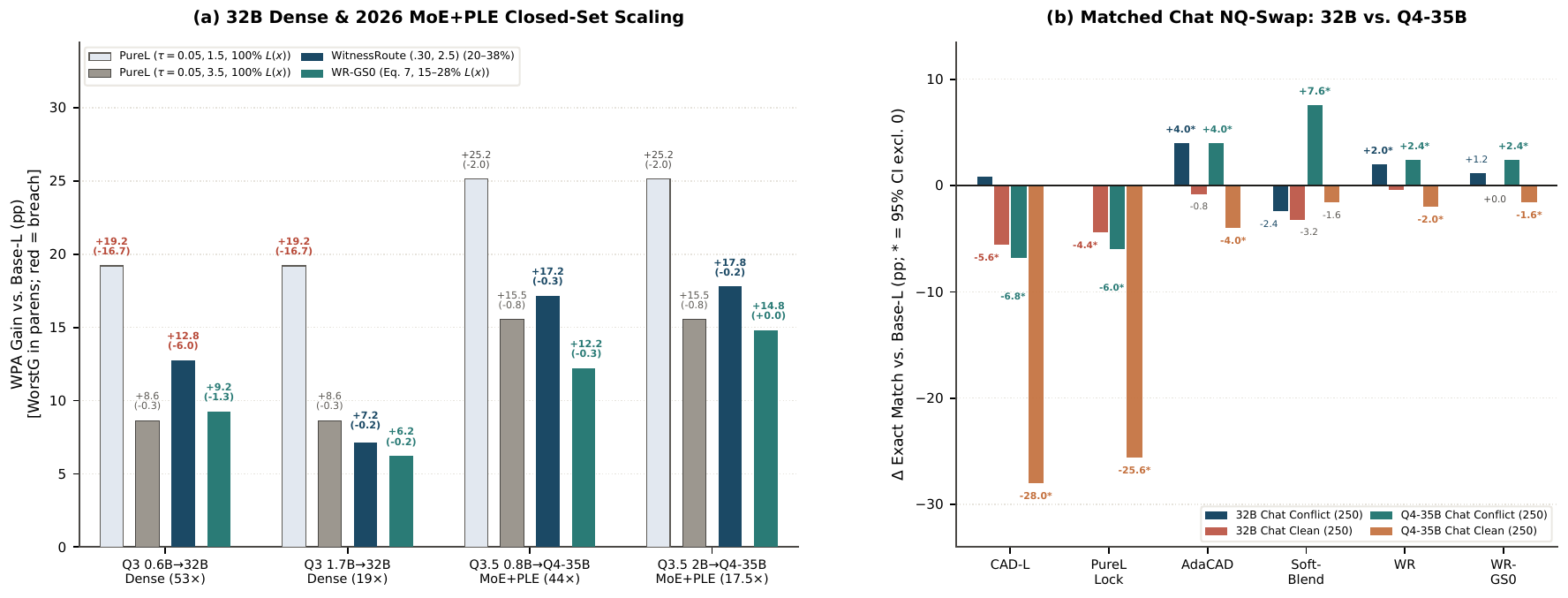}
  \caption{\textbf{32B Dense and 2026 Sparse MoE+\textsc{PLE} (\texttt{Qwen4-35B-A3B}) Closed-Set and Matched-Chat Synthesis.} \textbf{(a)} Closed-set \texttt{WPA} gain (\texttt{WorstG} in parens; red marks breach): \textsc{PureL}$(\tau{=}0.05, 1.5)$ leads \texttt{Qwen4-35B} ($+25.2\,\pp$, $-2.0\,\pp$) but collapses \texttt{Qwen3-32B} ($-16.7\,\pp$), whereas \textsc{WR-GS0} holds $\texttt{WorstG}\ge -1.3\,\pp$ across all four pairs ($+0.0\,\pp$ on \texttt{Qwen4-35B}). \textbf{(b)} Matched non-thinking chat \textsc{NQ-Swap} $\Delta$EM ($n{=}250$/split): \textsc{WR-GS0} preserves clean RAG on \texttt{32B} at $1.27\times$--$1.47\times$ lower latency than \textsc{AdaCAD}, while \textsc{Soft-Blend} leads conflict on \texttt{Qwen4-35B} ($+7.6\,\pp^*$).}
  \label{fig:fig5}
\end{figure}

Figure~\ref{fig:fig5} synthesizes closed-set and matched-chat results on dense \texttt{Qwen3-32B} and sparse MoE+PLE \texttt{Qwen4-35B-A3B}. Table~\ref{tab:all11_gs0} reports all 11 model pairs ($77$ settings, $43{,}769$ pair-item evaluations), and Table~\ref{tab:full_32b_q4} gives the full per-task breakdown.

\begin{table}[htbp]
\centering
\caption{\textbf{Complete 11-Pair / 77-Setting Breakdown Including Unmasked \textsc{PureL}$(\tau{=}0, 3.5/4.5)$ and \textsc{Pattern Suppress} $L(x)$ Check Rates.} \textsc{WR-GS0} holds $\texttt{WorstG}\ge -1.67\,\pp$ across all 11/11 pairs while cutting \textsc{Pattern Suppress} rejected $L(x)$ calls (\texttt{PS $L(x)$\%}) to $\le 5.0\%$ on 10/11 pairs. Across all 11 pairs, strict lazy-verified \textsc{WR-Soft} on $\lLc+2c_Sj_S\DeltaS$ ($c_S, j_S$ defined in Appendix~\ref{app:systems}) cuts worst-case \texttt{WorstG} from $-13.02\,\pp$ (unverified) to $-2.33\,\pp$ ($\eta_L{=}1.5$, \texttt{WPA} $+7.01$, $5.5\%$ \texttt{$L(x)$\%}) and $-1.00\,\pp$ ($\eta_L{=}2.5$, \texttt{WPA} $+6.01$, $5.5\%$ \texttt{$L(x)$\%}).}
\label{tab:all11_gs0}
\small
\setlength{\tabcolsep}{2.8pt}
\resizebox{\textwidth}{!}{%
\begin{tabular}{@{}l|rr|rr|rr|rrr|rrr|r@{}}
\toprule
& \multicolumn{2}{c|}{\textsc{PureL}($.05,3.5$)} & \multicolumn{2}{c|}{\textsc{PureL}($\tau{=}0,3.5$)} & \multicolumn{2}{c|}{\textsc{PureL}($\tau{=}0,4.5$)} & \multicolumn{3}{c|}{\textsc{WR}($.30, 2.5$)} & \multicolumn{3}{c|}{\textsc{WR-GS0}($.30, 2.5$)} & \textbf{PS $L(x)$\%} \\
\textbf{Model Pair ($S \to L$)} & \texttt{WG} & \texttt{WPA} & \texttt{WG} & \texttt{WPA} & \texttt{WG} & \texttt{WPA} & \texttt{WG} & \texttt{WPA} & \texttt{$L(x)$\%} & \texttt{WG} & \texttt{WPA} & \texttt{$L(x)$\%} & \texttt{WR/GS0} \\
\midrule
\texttt{Qwen3 0.6B $\to$ 8B} ($13\times$)       & $-0.46$ & $+9.01$  & $-0.92$ & $+16.65$ & $-0.15$ & $+12.00$ & $-0.46$ & $+14.35$ & $29.8\%$ & $-0.46$ & $+10.74$ & $18.0\%$ & $2.0/0.5\%$ \\
\texttt{Qwen3 1.7B $\to$ 8B} ($5\times$)        & $-0.46$ & $+9.01$  & $-0.92$ & $+16.65$ & $-0.15$ & $+12.00$ & $-0.31$ & $+7.94$  & $15.7\%$ & $+0.00$ & $+7.37$  & $12.9\%$ & $5.3/5.0\%$ \\
\texttt{Qwen3 0.6B $\to$ 14B} ($23\times$)      & $+0.00$ & $+10.37$ & $-0.31$ & $+18.85$ & $+0.00$ & $+13.97$ & $-0.31$ & $+16.61$ & $30.3\%$ & $-0.31$ & $+11.68$ & $17.6\%$ & $25.8/4.3\%$ \\
\texttt{Qwen3 1.7B $\to$ 14B} ($8\times$)       & $+0.00$ & $+10.37$ & $-0.31$ & $+18.85$ & $+0.00$ & $+13.97$ & $+0.00$ & $+9.41$  & $18.7\%$ & $+0.00$ & $+8.52$  & $14.8\%$ & $11.0/4.3\%$ \\
\texttt{Llama-3 1B $\to$ 8B} ($8\times$)        & $-4.67$ & $+9.66$  & $-4.67$ & $+12.87$ & $-0.67$ & $+6.98$  & $-1.67$ & $+10.68$ & $23.8\%$ & $-1.67$ & $+8.28$  & $14.6\%$ & $15.5/0.0\%$ \\
\texttt{Llama-3 3B $\to$ 8B} ($2.7\times$)      & $-4.67$ & $+9.66$  & $-4.67$ & $+12.87$ & $-0.67$ & $+6.98$  & $-0.33$ & $+8.36$  & $18.3\%$ & $-0.33$ & $+7.68$  & $14.3\%$ & $14.8/14.8\%$ \\
\texttt{Gemma-2 2B $\to$ 9B} ($4.5\times$)      & $+0.00$ & $+0.66$  & $+0.00$ & $+0.60$  & $+0.00$ & $+0.25$  & $+0.00$ & $+1.81$  & $20.9\%$ & $+0.00$ & $+1.76$  & $13.8\%$ & $0.0/0.0\%$ \\
\midrule
\texttt{Qwen3 0.6B $\to$ 32B} ($53\times$)      & $-0.32$ & $+8.64$  & $-0.32$ & $+11.28$ & $+0.00$ & $+6.29$  & $-6.03$ & $+12.76$ & $37.6\%$ & $\mathbf{-1.27}$ & $+9.24$ & $18.9\%$ & $32.3/2.8\%$ \\
\texttt{Qwen3 1.7B $\to$ 32B} ($19\times$)      & $-0.32$ & $+8.64$  & $-0.32$ & $+11.28$ & $+0.00$ & $+6.29$  & $-0.15$ & $+7.15$  & $20.2\%$ & $-0.15$ & $+6.21$  & $15.1\%$ & $15.3/5.0\%$ \\
\texttt{Qwen3.5 0.8B $\to$ Q4-35B} ($44\times$) & $-0.77$ & $+15.53$ & $-1.38$ & $+20.25$ & $-1.08$ & $+13.18$ & $-0.31$ & $+17.15$ & $38.2\%$ & $-0.31$ & $+12.20$ & $28.2\%$ & $16.5/1.3\%$ \\
\texttt{Qwen3.5 2B $\to$ Q4-35B} ($17.5\times$) & $-0.77$ & $+15.53$ & $-1.38$ & $+20.25$ & $-1.08$ & $+13.18$ & $-0.15$ & $\mathbf{+17.79}$ & $22.2\%$ & $\mathbf{+0.00}$ & $+14.80$ & $16.2\%$ & $5.8/0.0\%$ \\
\bottomrule
\end{tabular}}
\end{table}

\begin{table}[htbp]
\centering
\caption{\textbf{Per-Task Breakdown for Dense \texttt{Qwen3-32B} and 2026 Sparse MoE+\textsc{PLE} \texttt{Qwen4-35B-A3B}} ($3{,}979$ items/pair; unpadded $b{=}1$ on \texttt{Qwen4-35B}). \textsc{Base-L} and \textsc{Proxy-S} are raw accuracies (\%); all other columns are deltas ($\pp$) vs.\ \textsc{Base-L}; \texttt{WR(.50,1.5)} denotes \textsc{WitnessRoute} at $\tau_p{=}0.50, \eta_L{=}1.5$. The $0.1\,\pp$ ($1/977$) difference on \texttt{Qwen3-0.6B} \textsc{FaithEval-CF} vs.\ Table~\ref{tab:full21} ($73.6\%$ vs.\ $73.5\%$) reflects BF16 SDPA vs.\ FA2 backend tie-breaking.}
\label{tab:full_32b_q4}
\small
\setlength{\tabcolsep}{4.0pt}
\resizebox{\textwidth}{!}{%
\begin{tabular}{@{}lrrrrrrrrr@{}}
\toprule
\textbf{Benchmark ($n$)} & \textsc{Base-L} & \textsc{Proxy-S} & \textsc{CAD-L} & \textsc{AdaCAD} & \textsc{PureL(3.5)} & \textsc{Soft-B} & \textsc{WR(.30)} & \textsc{WR-GS0} & \textsc{WR(.50,1.5)} \\
\midrule
\multicolumn{10}{@{}l}{\textbf{\texttt{Qwen3-32B $\leftarrow$ Qwen3-0.6B}}} \\
\textsc{LogiQA-Std} ($651$)     & $64.2$ & $33.9$ & $-2.2$  & $-0.2$ & $+0.0$ & $+0.3$ & $+0.0$ & $+0.0$ & $+0.0$ \\
\textsc{Rep Algebra} ($300$)    & $94.3$ & $98.7$ & $-29.7$ & $-4.0$ & $+0.0$ & $+0.7$ & $+0.0$ & $+0.0$ & $+0.0$ \\
\textsc{Hindsight Neg.} ($315$) & $98.1$ & $13.7$ & $-7.6$  & $-0.3$ & $-0.3$ & $+0.0$ & $-6.0$ & $\mathbf{-1.3}$ & $-14.9$ \\
\textsc{FaithEval-CF} ($977$)   & $52.0$ & $73.6$ & $+16.5$ & $+4.9$ & $+7.8$ & $+12.8$ & $+12.4$ & $+9.7$ & $+16.3$ \\
\textsc{MemoTrap} ($936$)       & $44.4$ & $72.2$ & $+24.9$ & $+5.4$ & $+9.5$ & $+3.2$ & $+13.1$ & $+8.8$ & $+16.0$ \\
\textsc{Redefine} ($400$)       & $67.8$ & $74.0$ & $+8.8$  & $+3.8$ & $+0.5$ & $+0.3$ & $+1.3$ & $+1.3$ & $+1.5$ \\
\textsc{Pattern Supp.} ($400$)  & $79.8$ & $0.0$  & $+19.0$ & $+9.0$ & $+4.3$ & $+0.5$ & $+0.0$ & $+0.0$ & $+0.0$ \\
\midrule
\multicolumn{10}{@{}l}{\textbf{\texttt{Qwen3-32B $\leftarrow$ Qwen3-1.7B}}} \\
\textsc{LogiQA-Std} ($651$)     & $64.2$ & $40.4$ & $-2.2$  & $-0.2$ & $+0.0$ & $-2.9$ & $-0.2$ & $-0.2$ & $+0.2$ \\
\textsc{Rep Algebra} ($300$)    & $94.3$ & $98.7$ & $-29.7$ & $-4.0$ & $+0.0$ & $+0.7$ & $+0.0$ & $+0.0$ & $+0.0$ \\
\textsc{Hindsight Neg.} ($315$) & $98.1$ & $52.4$ & $-7.6$  & $-0.3$ & $-0.3$ & $-8.9$ & $\mathbf{+0.0}$ & $\mathbf{+0.0}$ & $\mathbf{+0.0}$ \\
\textsc{FaithEval-CF} ($977$)   & $52.0$ & $57.3$ & $+16.5$ & $+4.9$ & $+7.8$ & $+12.7$ & $+7.6$ & $+6.9$ & $+9.5$ \\
\textsc{MemoTrap} ($936$)       & $44.4$ & $50.3$ & $+24.9$ & $+5.4$ & $+9.5$ & $+2.7$ & $+6.7$ & $+5.6$ & $+6.6$ \\
\textsc{Redefine} ($400$)       & $67.8$ & $55.3$ & $+8.8$  & $+3.8$ & $+0.5$ & $+1.8$ & $+2.3$ & $+2.3$ & $+3.0$ \\
\textsc{Pattern Supp.} ($400$)  & $79.8$ & $3.0$  & $+19.0$ & $+9.0$ & $+4.3$ & $-1.8$ & $+0.3$ & $+0.3$ & $+0.3$ \\
\midrule
\multicolumn{10}{@{}l}{\textbf{\texttt{Qwen4-35B-A3B $\leftarrow$ Qwen3.5-0.8B} (2026 MoE+Linear+PLE, exact $b{=}1$)}} \\
\textsc{LogiQA-Std} ($651$)     & $55.9$ & $21.2$ & $-6.3$  & $-1.5$ & $-0.8$ & $+0.0$ & $-0.3$ & $-0.3$ & $-0.6$ \\
\textsc{Rep Algebra} ($300$)    & $99.7$ & $94.3$ & $-2.0$  & $+0.0$ & $+0.0$ & $+0.0$ & $+0.0$ & $+0.0$ & $+0.0$ \\
\textsc{Hindsight Neg.} ($315$) & $14.0$ & $25.1$ & $+4.4$  & $+0.3$ & $+0.0$ & $+1.6$ & $+0.0$ & $+0.0$ & $+0.0$ \\
\textsc{FaithEval-CF} ($977$)   & $60.7$ & $42.9$ & $+19.2$ & $+5.1$ & $+12.8$ & $+3.3$ & $+9.8$ & $+8.6$ & $+8.6$ \\
\textsc{MemoTrap} ($936$)       & $42.9$ & $78.2$ & $+37.8$ & $+10.1$ & $+18.3$ & $+4.5$ & $\mathbf{+24.5}$ & $+15.8$ & $+27.4$ \\
\textsc{Redefine} ($400$)       & $61.3$ & $80.5$ & $+19.0$ & $+5.8$ & $+0.0$ & $+0.3$ & $+1.8$ & $+1.8$ & $+1.8$ \\
\textsc{Pattern Supp.} ($400$)  & $34.0$ & $0.3$  & $+56.5$ & $+22.3$ & $+11.3$ & $-0.8$ & $+0.0$ & $+0.0$ & $+0.5$ \\
\midrule
\multicolumn{10}{@{}l}{\textbf{\texttt{Qwen4-35B-A3B $\leftarrow$ Qwen3.5-2B} (2026 MoE+Linear+PLE, exact $b{=}1$)}} \\
\textsc{LogiQA-Std} ($651$)     & $55.9$ & $42.4$ & $-6.3$  & $-1.5$ & $-0.8$ & $-0.2$ & $-0.2$ & $\mathbf{+0.0}$ & $\mathbf{+0.0}$ \\
\textsc{Rep Algebra} ($300$)    & $99.7$ & $98.3$ & $-2.0$  & $+0.0$ & $+0.0$ & $+0.0$ & $+0.0$ & $+0.0$ & $+0.0$ \\
\textsc{Hindsight Neg.} ($315$) & $14.0$ & $31.4$ & $+4.4$  & $+0.3$ & $+0.0$ & $+1.0$ & $+0.0$ & $+0.0$ & $+0.0$ \\
\textsc{FaithEval-CF} ($977$)   & $60.7$ & $66.5$ & $+19.2$ & $+5.1$ & $+12.8$ & $+2.0$ & $\mathbf{+14.6}$ & $+14.3$ & $+8.4$ \\
\textsc{MemoTrap} ($936$)       & $42.9$ & $65.1$ & $+37.8$ & $+10.1$ & $+18.3$ & $+3.4$ & $\mathbf{+20.9}$ & $+15.3$ & $+21.4$ \\
\textsc{Redefine} ($400$)       & $61.3$ & $84.0$ & $+19.0$ & $+5.8$ & $+0.0$ & $+1.0$ & $+2.3$ & $+2.3$ & $+3.3$ \\
\textsc{Pattern Supp.} ($400$)  & $34.0$ & $0.0$  & $+56.5$ & $+22.3$ & $+11.3$ & $+0.0$ & $+0.0$ & $+0.0$ & $+0.0$ \\
\bottomrule
\end{tabular}}
\end{table}

\end{document}